\documentclass[conference]{IEEEtran}
\usepackage[letterpaper,left=1.02in,right=1.026in,top=1in,bottom=1.04in]{geometry}
\usepackage{amsmath,amsfonts}
\usepackage{array}
\usepackage[caption=false,font=footnotesize]{subfig}

\usepackage{graphicx}
\usepackage[nocompress]{cite}
\usepackage{booktabs}
\usepackage[table]{xcolor}
\usepackage{textcomp}
\usepackage{stfloats}
\usepackage{microtype}
\usepackage{url}
\usepackage[hidelinks]{hyperref}
\hypersetup{
  pdftitle={REMCO: Resolution-Level Matryoshka Supervision for Learnable Token Compression in Visual Document Retrieval},
  pdfauthor={Zijing Cai, Yuzhe Wang, Fengbin Zhu, Wenjie Wang, Fuli Feng, Richang Hong, Meng Wang, Tat-Seng Chua},
  pdfsubject={Visual document retrieval},
  pdfkeywords={Matryoshka representation learning, token compression, vision-language models, visual document retrieval.}
}
\definecolor{lightgray}{gray}{0.92}
\newcommand{\bestscore}[1]{\textbf{#1}}
\newcommand{\secondscore}[1]{\underline{#1}}
\newcommand{\method}{\textsc{MURE}}
\newcommand{\newmethod}{\textsc{REMCO}}
\newcommand{\paradigm}{\texttt{X-VisEmb}}
\newcommand{\ie}{\emph{i.e.,}\ }
\newcommand{\eg}{\emph{e.g.,}\ }

\IEEEoverridecommandlockouts
\begin{document}

\title{REMCO: Resolution-Level Matryoshka\\Supervision for Learnable Token Compression\\in Visual Document Retrieval}

\author{
\IEEEauthorblockN{Zijing Cai$^{1*}$, Yuzhe Wang$^{1*}$, Fengbin Zhu$^{2\dagger}$, Wenjie Wang$^1$,\\
Fuli Feng$^1$, Richang Hong$^3$, Meng Wang$^3$, Tat-Seng Chua$^2$}
\IEEEauthorblockA{$^1$University of Science and Technology of China, Hefei, China\\
$^2$National University of Singapore, Singapore\\
$^3$Hefei University of Technology, Hefei, China}\thanks{\textsuperscript{*}Equal contribution.}\thanks{\textsuperscript{$\dagger$}Corresponding author.}}

\maketitle
\raggedbottom
\setlength{\dbltextfloatsep}{13pt plus 2pt minus 2pt}
\setlength{\dblfloatsep}{11pt plus 1pt minus 1pt}
\setlength{\textfloatsep}{13pt plus 2pt minus 2pt}
\clubpenalty=5000
\widowpenalty=5000
\displaywidowpenalty=5000

\begin{abstract}
Visual Document Retrieval (VDR) aims to retrieve relevant document pages by matching textual queries against page images.
Efficient VDR requires compact representations that preserve global layout and fine-grained details.
Our previous work, \method{}, introduced \paradigm{} to capture both at multiple resolutions.
\method{} reduces storage costs by clustering page vectors after training. However, its retrieval loss supervises the original page vectors, while MaxSim scores the cluster centroids.
We propose \newmethod{}, an end-to-end framework in which learnable target tokens replace clustering and aggregate whole-page and regional evidence into a compact, coarse-to-fine vector sequence.
Extending \method{}'s resolution-level Matryoshka supervision, we apply the retrieval loss directly to the prefix retained at each token budget.
Because candidate matches vary with prefix length, we jointly optimize shared query tokens across all prefixes, enabling budget selection without retraining.
At inference, training-free token dehomogenization attenuates redundant matching directions within query representations and across target-token groups without increasing token counts.
\newmethod{} outperforms the respective state-of-the-art baselines in our evaluation by 1.2 points in mean NDCG@5 on ViDoRe V1/V2 and 4.7 points in mean NDCG@10 on ViDoRe V3.
Separate efficiency tests confirm that \newmethod{} uses 22\% of ColQwen3.5's offline index storage and incurs \mbox{70--75\%} of its online retrieval~latency.
\end{abstract}


\section{Introduction}

\begin{figure}[!t]
  \centering
   \includegraphics[width=\columnwidth]{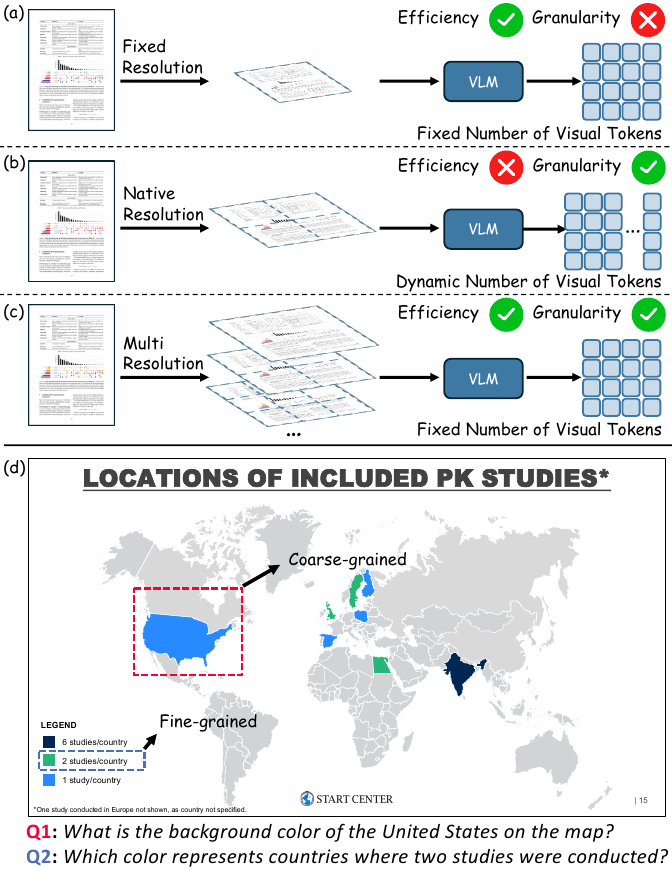}
  \caption{Comparison of visual document encoding strategies. Panels (a)--(c) show fixed-resolution, native-resolution, and multi-resolution encoding, respectively, with (c) producing compact representations. Panel (d) illustrates global map evidence for Q1 and local legend details for Q2.}
  \label{fig:motivation_and_case}
\end{figure}

Visual Document Retrieval (VDR) aims at searching for the most relevant visually-rich documents from a large-scale repository in response to a textual query~\cite{fayssecolpali, yuvisrag}.
In contrast to conventional document retrieval relying on lossy Optical Character Recognition (OCR) to transform document pages to linear text~\cite{kim2022ocr, xu2020layoutlm}, VDR treats document pages as holistic visual inputs, wherein the essential layout and visual information is preserved and exploited~\cite{lee2023pix2struct}.
Hence, effective visual document representation is very critical for VDR.
Recent research has increasingly used Vision-Language Models (VLMs) as document image encoders~\cite{meng2025vlm2vecv2}, motivated by the robust associations these models can establish between spatial pixel regions and semantic tokens~\cite{bordes2024intro}.

In pursuit of more powerful visual document representation, we rethink the spatial configuration of input images in existing VLM-based encoders for VDR, which handle the various image resolutions and aspect ratios in either a \emph{fixed-resolution} or a \emph{native-resolution} manner~\cite{wang2024qwen2,dehghani2023patch}.
As shown in Fig.~\ref{fig:motivation_and_case}(a), \emph{fixed-resolution} methods~\cite{Liu_2024_CVPR,fayssecolpali} resize an input image to a fixed resolution (\eg $336 \times 336$ pixels) before encoding.
Though computationally efficient, these models often fail to obtain the intricate, fine-grained nuances inherent in complex, information-dense document images~\cite{ye2023ureader}.
In contrast, \emph{native-resolution} methods~\cite{liu2024llavanext, wang2025internvl3} (see Fig.~\ref{fig:motivation_and_case}(b)) adapt the input resolution while preserving aspect ratios, gaining better perception of fine-grained visual features.
High-resolution document pages typically generate a large number of visual tokens~\cite{niu2025native}.
Storing one vector per visual token enlarges the index as resolution increases.
In late interaction, scoring cost scales with the product of query and document token counts.
Higher-resolution encoding alone lacks an explicit coarse-to-fine hierarchy integrating global layout and local details and supporting selectable retrieval budgets.

Our goal is to preserve coarse- and fine-grained page evidence for late interaction under fixed document and query token budgets.
Take Fig.~\ref{fig:motivation_and_case}(d) as an example.
Given Q1 (\ie \textit{``What is the background color of the United States on the map?''}), a model has to adopt a coarse-grained, high-level perspective to locate the region of the United States and identify the background color.
Comparably, Q2 (\ie \textit{``Which color represents countries where 2 studies were conducted?''})  demands a shift to a fine-grained perspective to extract the correct color cue from the map's legend.
To capture multi-scale perspectives, as illustrated in Fig.~\ref{fig:motivation_and_case}(c), we use the multi-resolution sampling strategy of \method{}~\cite{zhu2026mure} to encode document images at several scales.
To reduce index storage and online inference costs, we compress multi-resolution evidence into a fixed number of target tokens.

\begin{figure}[!t]
  \centering
  \subfloat[ViDoRe V1\label{fig:prelim_v1}]{\includegraphics[width=0.47\columnwidth]{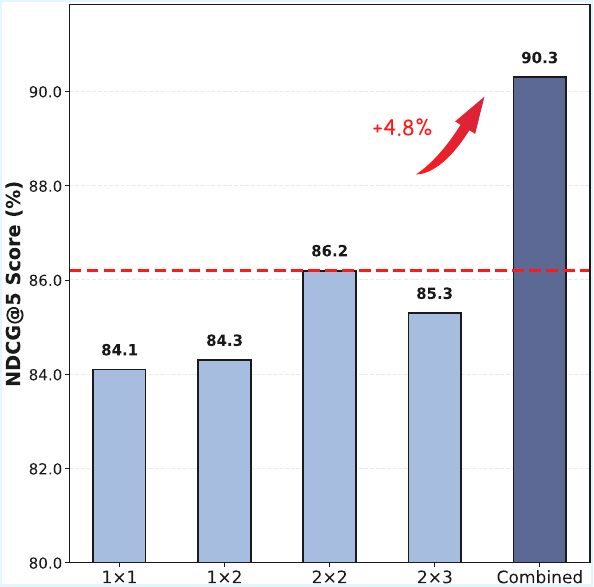}}
  \hfil
  \subfloat[ViDoRe V2\label{fig:prelim_v2}]{\includegraphics[width=0.47\columnwidth]{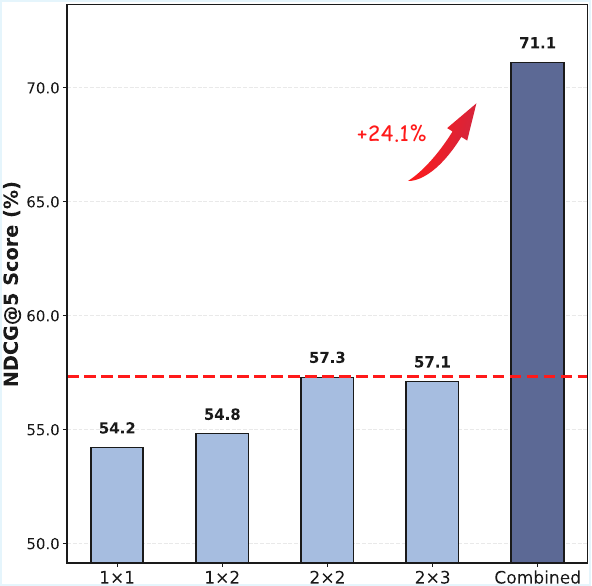}}
  \caption{Performance of single-granularity encodings and the combined selector. Results on ViDoRe V1 and V2 are reported using NDCG@5 with ColPali. Panels show (a) ViDoRe V1 and (b) ViDoRe V2.}
    \label{fig:preliminary}
\end{figure}

\begin{figure}[t]
  \centering
  \includegraphics[width=\columnwidth]{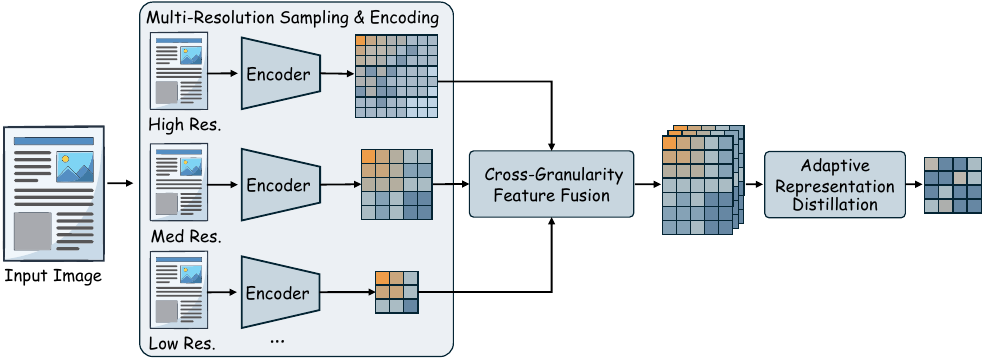}
  \caption{Overview of the \paradigm{} paradigm. The paradigm integrates multi-resolution sampling and encoding, cross-granularity feature fusion, and adaptive representation distillation.}
  \label{fig:paradigm}
\end{figure}

To examine the potential of complementary resolutions, we conducted a preliminary study with the ColPali model~\cite{fayssecolpali}, as reported in our MURE work\cite{zhu2026mure}.
For each query, we used relevance judgments to select the sampling grid with the highest NDCG@5 among $1\times1$, $1\times2$, $2\times2$, and $2\times3$.
As shown in Fig.~\ref{fig:preliminary}, this idealized selection improved NDCG@5 by 4.8\% on ViDoRe V1~\cite{fayssecolpali} and 24.1\% on ViDoRe V2~\cite{mace2025vidorebenchmarkv2raising} relative to the best single resolution on each benchmark.
These gains indicate that different queries favor different granularities.
To preserve complementary evidence across scales in a single compact page representation, we introduced \paradigm{} (Fig.~\ref{fig:paradigm}) in MURE. This paradigm integrates \emph{multi-resolution sampling and encoding}, \emph{cross-granularity feature fusion}, and \emph{adaptive representation distillation}.
During training, \method{} uses resolution-level Matryoshka representation learning (RMRL)~\cite{zhu2026mure} to jointly optimize coarse-to-fine nested representations for flexible token budgets.
During offline indexing, it compresses the learned page vectors to the desired budget using hierarchical agglomerative clustering (HAC).

Despite its effectiveness, \method{} decouples representation learning from token compression. Specifically, it optimizes the retrieval objective on uncompressed page representations during training but performs retrieval over compressed representations obtained through post-hoc hierarchical agglomerative clustering (HAC) at inference. This discrepancy is particularly problematic for late-interaction retrieval, where relevance is determined by fine-grained token-level matches. Since HAC relies solely on intra-document similarity, it cannot explicitly account for the contribution of individual page vectors to query–document relevance. Consequently, vectors that appear redundant within a document may still provide complementary evidence for different queries, and merging them may compromise retrieval effectiveness.

To address this limitation, we propose \newmethod{}
(Fig.~\ref{fig:main_model}), an end-to-end framework that
integrates token compression into retrieval training for visual
document retrieval. Building on the multi-resolution hierarchy
of \method{}, \newmethod{} employs a shared native-resolution
VLM to encode both whole-page views
and fine-grained regional crops. At each resolution level,
learnable target tokens aggregate visual evidence into a
compact set of representations. These tokens are progressively
concatenated across resolution levels to form nested document
prefixes, each corresponding to a different token budget.
By applying RMRL directly to these compact prefixes, we
explicitly optimize the representations used for late-interaction
retrieval. To maintain consistent query--document alignment
across budgets, we further introduce a shared set of learnable
query tokens and jointly optimize them against all document
prefixes, enabling a single compact query representation to
support multiple document token budgets.

While retrieval supervision encourages the preservation of
discriminative evidence, it does not explicitly enforce
diversity among the learned tokens. Consequently, multiple
tokens may encode overlapping information and contribute
redundant matching signals during late interaction, limiting
the effective utilization of the available token budget.
To mitigate this issue, we introduce a training-free token
dehomogenization strategy at inference time. Specifically,
we apply query whitening to reduce redundancy within query
representations and target-group residual updates to attenuate
shared representation components across resolution levels.
These operations promote complementary matching signals
without introducing additional tokens or requiring further
training.

Building upon the multi-resolution hierarchy and RMRL
introduced in our preliminary work,
\method{}~\cite{zhu2026mure}, this work makes the following
five contributions:

\begin{itemize}

    \item We propose a retrieval-supervised token compression
    mechanism that replaces post-hoc hierarchical clustering
    with learnable target tokens, directly optimizing compact
    page representations for late-interaction retrieval.
    Under matched document token budgets, \newmethod{}
    improves retrieval effectiveness on average across
    ViDoRe V1 and V2 while substantially reducing offline
    encoding time compared with HAC.

    \item We extend learnable token compression to the query
    side and jointly optimize query and document representations
    under multi-budget retrieval supervision. This enables a
    single fixed-length query representation to effectively
    match nested document representations across multiple
    token budgets without budget-specific retraining.

    \item We introduce a training-free token dehomogenization
    strategy that mitigates intra-query and cross-resolution
    redundancy through query whitening and target-group
    residual updates, respectively, improving the utilization
    of compact representations without increasing token counts.

    \item We generalize \paradigm{} to native-resolution
    vision-language backbones of varying model sizes.
    Through controlled experiments, we demonstrate that
    multi-resolution encoding consistently benefits retrieval
    over whole-page encoding alone under a fixed
    token budget.

    \item We conduct extensive experiments on ViDoRe V1,
    V2, and V3, demonstrating that \newmethod{} achieves
    superior retrieval effectiveness over strong VDR
    baselines while substantially reducing index storage
    requirements and online retrieval latency.

\end{itemize}

\suppressfloats[t]

\section{Related Work}

\subsection{Visual Document Retrieval}
Visual Document Retrieval (VDR) models treat document pages as holistic visual representations, in contrast to traditional OCR-based pipelines that typically discard layout and visual cues~\cite{xu2020layoutlm,kim2022ocr}.
Current approaches fall into {2} main categories: \emph{Single-Vector VDR} and \emph{Multi-Vector VDR}.
\emph{Single-Vector VDR} methods~\cite{ma2024unifying,yuvisrag} encode each document image into a fixed-size embedding through mean pooling or special tokens (\eg \texttt{[EOS]}), which often leads to the loss of fine-grained visual details demanded for precise matching ~\cite{fayssecolpali}.
To mitigate information compression, \emph{Multi-Vector VDR} methods~\cite{fayssecolpali,masry2025colmate,cui2025attention,xiao2026metaembed} adopt the late-interaction mechanism and represent each document page as a sequence of patch embeddings to compute relevance via \texttt{MaxSim} operations~\cite{khattab2020colbert}.
They achieve superior accuracy, particularly on documents with high information density, but at the cost of substantially increased storage requirements and inference latency.
To alleviate these issues, visual token compression~\cite{ma2025towards,xiao2026metaembed,yao2025towards} has been explored to reduce index size by pruning or condensing redundant tokens.
\method{}~\cite{zhu2026mure} combines multi-resolution encoding with resolution-level Matryoshka representation learning (RMRL) to integrate complementary global and local evidence.
\newmethod{} builds on this framework with learnable token compression to jointly learn coarse-to-fine nested document representations for flexible retrieval budgets.
Learnable target tokens strengthen this hierarchy with compact, input-dependent tokens directly optimized under the RMRL retrieval objective, replacing \method{}'s post-hoc hierarchical clustering.

\subsection{Image Representation}
{\spaceskip=0.25em plus 0.22em minus 0.08em
The encoding of inputs into a unified semantic space~\cite{tschannen2025siglip, li2023blip}, i.e. semantic representation~\cite{cai2024mptfwa}, constitutes a cornerstone for diverse downstream tasks~\cite{mathew2021docvqa,zhu2022towards}.
With the rapid advancement of large vision–language models (VLMs), recent work has increasingly leveraged VLM-based architectures to learn such representations~\cite{wei2026deepseek,fayssecolpali,jian2025rzenembed}.
Existing visual encoding strategies can be broadly classified into \emph{Fixed-Resolution}, \emph{Dynamic-Resolution} and \emph{Hybrid-Resolution} methods based on how they handle variations in image resolution and aspect ratio.
{\emph{Fixed-Resolution} methods, like LLaVA-1.5~\cite{Liu_2024_CVPR} and PaliGemma~\cite{beyer2024paligemma}, resize the input image to a fixed dimension (\eg $336 \times 336$) prior to VLM encoding.}
Despite their computational efficiency and structural simplicity, representations in this category often struggle to adequately capture the fine-grained nuances of complex, information-dense images~{\cite{niu2025native, ye2023ureader}}.
\emph{Dynamic-Resolution} methods enhance the representation of fine-grained visual information by employing either adaptive image cropping~\cite{liu2024llavanext,wang2025internvl3,li2024monkey} or native resolution encoding~\cite{wang2024qwen2,dehghani2023patch}.
However, these approaches tend to suffer from a ``resolution dilemma'', as the highly variable and excessive number of visual tokens would lead to significant indexing storage and computational overhead~\cite{niu2025native, li2025tokenpacker}.
\emph{Hybrid-Resolution} methods, such as Cambrian-1~\cite{tong2024cambrian}, combine visual features from multiple encoders operating at different input resolutions.
\newmethod{} encodes whole-page views and enlarged regional crops with a shared VLM to capture complementary global layout and local details.
The resulting features are organized by spatial granularity, providing the basis for coarse-to-fine document representations.\par}

\subsection{Matryoshka Representation Learning}
Matryoshka Representation Learning (MRL)~\cite{kusupati2022matryoshka} applies a nested structure to high-dimensional vectors, explicitly imposing an order of importance across different representation granularities, facilitating elastic truncation to satisfy varying computational budgets.
It has been widely adopted in recent embedding models~\cite{zhang2024mgte, gunther2025jina, zhang2025qwen3}, and extended to the token sequence level.
For example, $M^3$~\cite{caimatryoshka}, MQT~\cite{hu2024matryoshka}, and MetaEmbed~\cite{xiao2026metaembed} leverage hierarchical spatial pooling or learnable queries to construct nested token sequences for flexible sequence management.
ResComEmb~\cite{cai2026rescomemb} combines residual homogeneity compression with nested retrieval supervision to learn compact multi-granular embeddings at different budgets.
RMRL in \method{}~\cite{zhu2026mure} jointly supervises nested document prefixes organized by spatial granularity.
\newmethod{} preserves this coarse-to-fine hierarchy and applies the inherited retrieval objective directly to compact target tokens.
This aligns multi-granular evidence aggregation with retrieval supervision across budgets, enabling prefix selection without retraining.

\flushbottom
\begin{figure*}[!t]
  \centering
  \includegraphics[width=\textwidth]{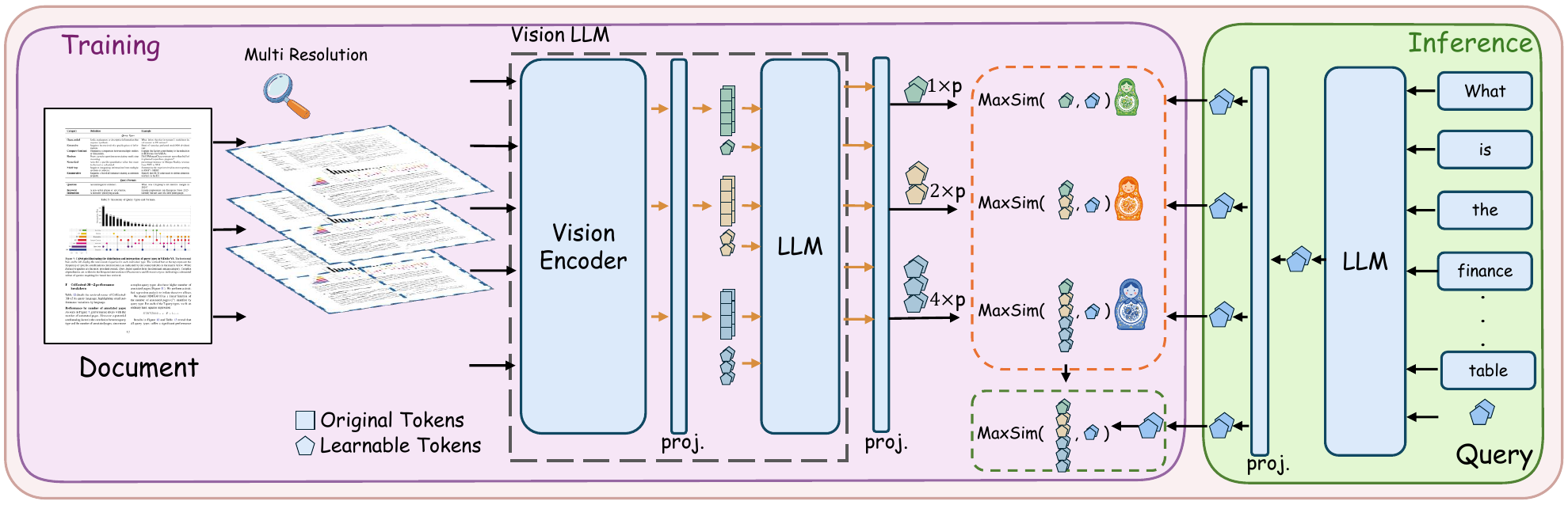}
    \caption{Overall architecture of \newmethod{}. Learnable target and query tokens produce compact retrieval representations, while RMRL supervises nested target-token prefixes. ``Original Tokens'' denotes visual or text input tokens. ``Learnable Tokens'' denotes learnable target or query input tokens. $S\times p$ denotes the target-token count at a granularity level with $S$ page divisions and $p$ learnable target tokens per division.}
  \label{fig:main_model}
\end{figure*}

\section{\newmethod{} Framework}

\subsection{Preliminary}

\subsubsection{Task Definition}
Let $\mathcal{C} = \{doc_1, doc_2, \dots, doc_{|\mathcal{C}|}\}$ denote a collection of documents, where each document $doc_i$ comprises $P_i$ page images.
{We denote the set of all page images in $\mathcal{C}$ by $\mathcal{P} = \{p_1, p_2, \dots, p_N\}$, where $p_j$ is the $j$-th page image and $N = \sum_{i=1}^{|\mathcal{C}|} P_i$ is the total number of pages.}
Given a textual query $q$, a scoring function $s(q, p)$ is employed to quantify the semantic relevance between query $q$ and each page image $p \in \mathcal{P}$.
The objective is to obtain the top-$K$ page images from $\mathcal{P}$ that are most relevant to $q$.

\subsubsection{Preliminary Study}
\label{sec:preliminary}
To validate our hypothesis that multi-resolution sampling benefits document image representation and thereby improves model performance, we conduct a preliminary study using a combined selector.
Specifically, we define a set of granularity configurations $\mathcal{G} = \{1\times1, 1\times2, 2\times2, 2\times3\}$, representing diverse aspect-ratio preserving grids.
We respectively train a VDR model for each granularity $g \in \mathcal{G}$ on the ViDoRe V1~\cite{fayssecolpali} training set.
During evaluation, we test these models on both ViDoRe V1~\cite{fayssecolpali} and ViDoRe V2~\cite{mace2025vidorebenchmarkv2raising} test sets.
Let $\mathcal{Q} = \{q_1, \dots, q_{|\mathcal{Q}|}\}$ denote a set of evaluation queries, where $|\mathcal{Q}|$ is the total number of queries.
For each query $q_i \in \mathcal{Q}$, we compute the model performance (\ie NDCG@5) under each granularity, yielding a set of scores $\{r_{i}^{1\times1}, r_{i}^{1\times2}, r_{i}^{2\times2},r_{i}^{2\times3}\}$.
{The oracle score for $q_i$ is the highest NDCG@5 across the four grids.}
\begin{equation}
    r^*_i = \max_{g \in \mathcal{G}} (r_{i}^{g}).
\end{equation}
The combined performance is computed based on their optimal scores $r_{i}^{*}$ across all queries.
We present the preliminary experiment results in Fig.~\ref{fig:preliminary} and observe that the combination method consistently outperforms the strongest single-resolution baseline, yielding +$\textbf{4.8}$\%  and +$\textbf{24.1}$\%  relative improvement on ViDoRe V1~\cite{fayssecolpali} and  ViDoRe V2~\cite{mace2025vidorebenchmarkv2raising}, respectively.
These results support the presence of complementary matching evidence across scales and motivate learning a unified model that can integrate it.

\subsection{\paradigm{} Paradigm}
As shown in Fig.~\ref{fig:paradigm}, the \paradigm{} paradigm includes 3 key stages:
\begin{itemize}
\item \textbf{Multi-Resolution Sampling and Encoding}:
To capture both global layout structure and fine-grained local details, multi-resolution sampling constructs whole-page views and regional crops at different granularities.
A shared vision encoder maps these complementary views into a common latent space.
\item \textbf{Cross-Granularity Feature Fusion}:
Subsequently, features from different resolutions are fused to exploit their complementary strengths, integrating local details with global semantics.
This yields a holistic, hierarchical document representation that retains both the overall structure and local content.
\item \textbf{Adaptive Representation Distillation}:
The hierarchical representations are adaptively compressed into a compact form to balance retrieval effectiveness and efficiency.
This reduces index storage and late-interaction computation while retaining visual evidence across granularities.
\end{itemize}

{\spaceskip=0.25em plus 0.22em minus 0.08em
As illustrated in Fig.~\ref{fig:main_model}, \textbf{\newmethod{}} instantiates \paradigm{}, using multi-resolution sampling with predefined granularity levels and LLM self-attention to integrate complementary visual evidence.
RMRL jointly optimizes coarse-to-fine nested representations, supporting retrieval at multiple budgets without retraining.
Learnable target tokens strengthen this hierarchy by aggregating multi-granular evidence into compact outputs directly supervised by RMRL.
Learnable query tokens similarly provide compact query representations.
Contextualized token outputs are projected into a shared retrieval space for late interaction, using the document prefix selected for the deployment budget.\par}

\subsection{Multi-Resolution Sampling and Encoding}
\label{sec:sampling}

The {\newmethod{}} framework employs a hierarchical multi-resolution sampling strategy to capture document semantics across varying scales.
Let $\mathbf{I} \in \mathbb{R}^{H \times W}$ denote the input document image.
A set of granularity levels is defined as $\mathcal{G} = \{g_1, g_2, \dots, g_L\}$, where each level $g_k$ corresponds to a specific grid layout of $h_k \times w_k$ (\eg $1\times1, 1\times2, \dots$). For a specific level $k$, the image $\mathbf{I}$ is spatially partitioned into $h_k \times w_k$ local regions.
{Regional crops are enlarged to the page dimensions and dynamically resized by the image processor within a per-crop visual-token budget, forming the sub-image batch $\mathbf{P}^{(k)}$.}
Subsequently, a shared visual encoder $\Phi_{\text{vis}}(\cdot)$ processes $\mathbf{P}^{(k)}$ and produces visual tokens in the LLM input space.
The visual representation for the $k$-th scale is therefore:
\begin{equation}
    \mathbf{V}^{(k)} = \Phi_{\text{vis}}(\mathbf{P}^{(k)}) \in \mathbb{R}^{M_k \times d},
\end{equation}
where $d$ represents the LLM hidden dimension, and $M_k$ denotes the total number of visual tokens {across the $h_k \times w_k$ regions at level $k$}.
The resulting multi-scale feature set $\mathcal{V} = \{\mathbf{V}^{(1)}, \dots, \mathbf{V}^{(L)}\}$ constitutes a visual pyramid, preserving both global layout structures and fine-grained local details.

\subsection{Cross-Granularity Feature Fusion}
\label{sec:fusion}

\subsubsection{Hierarchical Document Representation}

To synthesize the hierarchical visual information, the multi-granular feature set $\mathcal{V}$ is first aggregated into a unified input sequence.
{To obtain compact retrieval outputs from this fusion, we associate each granularity level $g_k$ with a group of learnable target tokens $\mathbf{R}^{(k)} \in \mathbb{R}^{n_k \times d}$, where $n_k$ is the number of tokens allocated to that level.
These trainable input embeddings are shared across documents and optimized jointly with the retrieval model.
The visual groups are arranged from coarse to fine, with each learnable group placed immediately after its corresponding visual tokens:
\begin{equation}
    \mathbf{X} = \operatorname{Concat}\bigl(
    \mathbf{V}^{(1)}, \mathbf{R}^{(1)}, \dots,
    \mathbf{V}^{(L)}, \mathbf{R}^{(L)}\bigr).
\end{equation}}

Subsequently, the concatenated sequence $\mathbf{X}$ is fed into the LLM backbone of the VLM, denoted as $\Phi_{\text{llm}}(\cdot)$.
This module utilizes its inherent self-attention mechanism to effectively fuse the multi-scale features, capturing dependencies between global structure and local details.
{Under the backbone's causal attention, the learnable tokens at level $k$ can access their corresponding visual group and the preceding groups, allowing their outputs to integrate current-scale evidence with coarser context.
For retrieval, $\Phi_{\text{llm}}(\mathbf{X})\in\mathbb{R}^{N_R\times d}$ denotes the contextualized hidden states selected at the learnable target-token positions.}
Following this, a {shared} linear projection layer $\Psi_{\text{proj}}(\cdot)$ is employed to compress the high-dimensional outputs into a compact embedding space.
\begin{equation}
    \mathbf{H} = \Psi_{\text{proj}}(\Phi_{\text{llm}}(\mathbf{X})).
\end{equation}
{The resulting $\mathbf{H} \in \mathbb{R}^{N_R \times d_e}$ contains $N_R=\sum_{k=1}^{L}n_k$ target tokens, where $d_e$ is the retrieval embedding dimension.}

\subsubsection{Resolution-Level Matryoshka Representation Learning}
To facilitate the synergistic integration of multi-granularity features,
{we use resolution-level Matryoshka representation learning (\textbf{RMRL}) to jointly optimize coarse-to-fine document representations at multiple retrieval budgets.}
Let $\mathbf{H}^{(k)} \in \mathbb{R}^{n_k \times d_e}$ represent the {group of target-token outputs associated with granularity level $g_k$.}
To construct the Matryoshka structure, a nested representation sequence $\mathbf{D}^{(1)} \subset \mathbf{D}^{(2)} \subset \dots \subset \mathbf{D}^{(L)}$ is generated.
The representation at level $k$, denoted as $\mathbf{D}^{(k)}$, is formed by concatenating all token subsets from the coarsest level up to level $k$:
\begin{equation}
    \mathbf{D}^{(k)} = \operatorname{Concat}(\mathbf{H}^{(1)}, \mathbf{H}^{(2)}, \dots, \mathbf{H}^{(k)}).
\end{equation}
{The selected budget is $N_d=|\mathbf{D}^{(k)}|=\sum_{\ell=1}^{k}n_\ell$, where $\ell$ indexes levels. $N_R$ is the full length.}
In this hierarchy, $\mathbf{D}^{(1)}$ serves as the coarsest global image representation (derived from the $1\times1$ view).
Subsequent levels $\mathbf{D}^{(k)}$ (where $k>1$) progressively incorporate finer visual cues, resulting in holistic image representations with increasingly higher granularity.
{Each compact prefix receives its own retrieval loss, directly training the learnable target tokens to aggregate matching evidence at every supported budget.}

\subsection{Model Training}

\subsubsection{Late Interaction}
The query $q$ is encoded by {the VLM} to yield {a compact query representation $\mathbf{Q} \in \mathbb{R}^{N_q \times d_e}$}, where $N_q$ denotes the number of query tokens.
{We append learnable query tokens to the query text and retain their contextualized hidden states. The same projection used for documents maps these states into the shared retrieval space.}
To quantify the relevance between the query and the document representation at granularity level $k$, we use MaxSim.
Formally, the score is computed by aggregating the maximum similarity of each query token against the {target tokens} in $\mathbf{D}^{(k)}$:
\begin{equation}
    s(q, \mathbf{D}^{(k)}) = \sum_{i=1}^{N_q} \max_{j=1}^{|\mathbf{D}^{(k)}|} (\mathbf{q}_i \cdot (\mathbf{d}_j^{(k)})^\top)
\end{equation}
where $\mathbf{q}_i \in \mathbf{Q}$ and $\mathbf{d}_j^{(k)} \in \mathbf{D}^{(k)}$ represent the $i$-th query token and the $j$-th {target token} at granularity level $k$, respectively.

\subsubsection{{Resolution-Level} Matryoshka Training Objective}
To enforce simultaneous optimization across all granularity levels, a joint loss function is formulated based on the InfoNCE objective.
Consider a training batch $\mathcal{B} = \{(q_i, p_i)\}_{i=1}^{B}$ containing $B$ query-page pairs.
For a specific granularity level $k$, let $\mathbf{D}_i^{(k)}$ denote the nested representation of page $p_i$ at this level.
{The contrastive loss compares the positive page $p_i$ with the candidate pages in $\mathcal{C}_i$:}
{\begin{equation}
    \mathcal{L}_{\text{NCE}}^{(k)}(q_i) =
    -\log \frac{\exp(s(q_i, \mathbf{D}_i^{(k)})/\tau)}
    {\sum_{p \in \mathcal{C}_i} \exp(s(q_i, \mathbf{D}_p^{(k)})/\tau)}.
\end{equation}}
{Here, $\mathbf{D}_p^{(k)}$ denotes the representation of candidate page $p$, and $\tau$ is the contrastive temperature. The candidate set $\mathcal{C}_i$ contains the positive page, the other pages in the batch, and a query-specific hard negative.}

The final training objective aggregates these losses across all defined granularity levels $L$:
{\begin{equation}
    \mathcal{L}_{\text{total}} = \frac{1}{L} \sum_{k=1}^{L} \frac{1}{B} \sum_{i=1}^{B} \mathcal{L}_{\text{NCE}}^{(k)}(q_i).
\end{equation}
Equal weighting supervises every prefix for retrieval, encouraging coarse representations to retain global evidence and larger prefixes to incorporate finer matching cues. Jointly training the learnable query and target tokens with this objective brings compact evidence aggregation directly under the same multi-budget retrieval supervision.}

\subsection{{Inference-Time Token Dehomogenization and Retrieval}}
\label{sec:inference}
{At inference, we apply training-free target-group residual updates and query whitening to attenuate shared matching directions in compact representations. Token counts remain unchanged, and transformed outputs are normalized before indexing and retrieval.}

\subsubsection{{Target-Group Residual Updates}}
{During offline indexing, we process the target-token groups from coarse to fine, retaining $\widetilde{\mathbf{H}}^{(1)}=\mathbf{H}^{(1)}$. For $k>1$, row $\ell$ of $\mathbf{A}^{(k)}\in\mathbb{R}^{(k-1)\times d_e}$ is the normalized mean of the $n_\ell$ tokens in $\widetilde{\mathbf{H}}^{(\ell)}$, with $\ell=1,\dots,k-1$. The residual transformation attenuates components aligned with these directions. The transformed groups preserve their order, and $\widetilde{\mathbf{D}}^{(k)}$ concatenates the first $k$ groups:
\begin{equation}
    \widetilde{\mathbf{H}}^{(k)} = \mathbf{H}^{(k)}
    - \frac{\beta}{k-1}\mathbf{H}^{(k)}(\mathbf{A}^{(k)})^\top\mathbf{A}^{(k)}.
\end{equation}
Here, $\mathbf{H}^{(k)}(\mathbf{A}^{(k)})^\top$ measures token alignment with the preceding group means, and multiplication by $\mathbf{A}^{(k)}$ combines these alignments into a shared-direction correction. The factor $1/(k-1)$ averages the correction across reference groups, while $\beta$ controls its attenuation strength.}

\subsubsection{{Query Whitening}}
{We use Query Whitening to denote regularized fractional spectral reweighting of the query tokens. Let $\mathbf{U}\in\mathbb{R}^{N_q\times N_q}$ contain orthonormal eigenvectors of the uncentered query-token Gram matrix $\mathbf{Q}\mathbf{Q}^{\top}$, with column $r$ corresponding to eigenvalue $\lambda_r$ ($r=1,\dots,N_q$). Fractional ridge weights $w_r=(\lambda_r+\rho)^{-\alpha/2}$ (collected in $\mathbf{w}=(w_1,\dots,w_{N_q})^\top$), with strength $\alpha$ and regularization $\rho>0$, assign smaller weights to larger eigenvalues.}
During the online retrieval stage, the relevance score is computed by applying the MaxSim operation between {the transformed query $\widetilde{\mathbf{Q}}$ and the selected target-token prefix $\widetilde{\mathbf{D}}^{(k)}$, with
\begin{equation}
    \widetilde{\mathbf{Q}} = \mathbf{U}\operatorname{diag}(\mathbf{w})\mathbf{U}^{\top}\mathbf{Q}.
\end{equation}
Here, $\mathbf{U}^{\top}\mathbf{Q}$ expresses query-token evidence in the eigenbasis of this Gram matrix, and $\operatorname{diag}(\mathbf{w})$ downweights dominant modes with diagonal entries $w_r$. Mapping back with $\mathbf{U}$ preserves the query-token count and retrieval embedding dimension.}

\raggedbottom
\newcommand{\remcoGrayLabel}[2]{\multicolumn{1}{@{}>{\columncolor{lightgray}[\tabcolsep][\dimexpr\linewidth-#1+\tabcolsep\relax]\raggedright\arraybackslash}m{#1}}{#2}}

\begingroup
\color{black}
\begin{table*}[!t]
    \color{black}
    \centering
    \caption{Retrieval Performance on ViDoRe V1/V2 (NDCG@5). Avg. is the 14-task mean. Superscripts denote target-token budgets. Bold/underline mark the best/second-best distinct available scores per parameter group}
    \label{tab:main_results_v1v2}
    \fontsize{7.8}{9.55}\selectfont
    \setlength{\tabcolsep}{0.35pt}
    \renewcommand{\arraystretch}{1.02}
    \begin{tabular*}{\textwidth}{@{\extracolsep{\fill}}>{\raggedright\arraybackslash}m{0.183\textwidth}
        >{\centering\arraybackslash}m{22.4pt}
        *{3}{>{\centering\arraybackslash}m{17.3pt}}
        >{\centering\arraybackslash}m{18.9pt}
        >{\centering\arraybackslash}m{18.2pt}
        >{\centering\arraybackslash}m{19.7pt}
        >{\centering\arraybackslash}m{21.9pt}
        >{\centering\arraybackslash}m{20.1pt}
        >{\centering\arraybackslash}m{18.2pt}
        >{\centering\arraybackslash}m{17.1pt}
        >{\centering\arraybackslash}m{30.7pt}
        >{\centering\arraybackslash}m{20.8pt}
        >{\centering\arraybackslash}m{25.6pt}
        >{\centering\arraybackslash}m{29.9pt}
        *{3}{>{\centering\arraybackslash}m{17pt}}@{}}
        \toprule
        & & \multicolumn{10}{c}{\textbf{ViDoRe V1}} & \multicolumn{4}{c}{\textbf{ViDoRe V2}} & \multicolumn{3}{c}{\textbf{Average}} \\
        \cmidrule(lr){3-12} \cmidrule(lr){13-16} \cmidrule(l){17-19}
        \textbf{Model} & {\fontsize{6.55}{8.0}\selectfont\textbf{Params}} &
        {\fontsize{6.55}{8.0}\selectfont\shortstack{ArXiv\\QA}} & {\fontsize{6.55}{8.0}\selectfont\shortstack{Doc\\VQA}} &
        {\fontsize{6.55}{8.0}\selectfont\shortstack{Info\\VQA}} & {\fontsize{6.55}{8.0}\selectfont\shortstack{Shift\\Project}} &
        {\fontsize{6.55}{8.0}\selectfont AI} & {\fontsize{6.55}{8.0}\selectfont Energy} &
        {\fontsize{6.55}{8.0}\selectfont\shortstack{Govern-\\ment}} & {\fontsize{6.55}{8.0}\selectfont\shortstack{Health-\\care}} &
        {\fontsize{6.55}{8.0}\selectfont\shortstack{TabF\\QuAD}} & {\fontsize{6.55}{8.0}\selectfont\shortstack{TAT-\\DQA}} &
        {\fontsize{6.55}{8.0}\selectfont\shortstack{Biomedical\\Lectures}} &
        {\fontsize{6.55}{8.0}\selectfont\shortstack{ESG\\Reports}} & {\fontsize{6.55}{8.0}\selectfont\shortstack{ESG\\(Human)}} &
        {\fontsize{6.55}{8.0}\selectfont\shortstack{Economics\\Reports}} & \textbf{V1} & \textbf{V2} & \textbf{Avg.} \\
        \midrule
        \multicolumn{19}{@{}l}{\textit{0.8B}} \\
        Hydra~\cite{georgiou2026hydra} & 0.8B & 85.1 & \secondscore{61.3} & 90.6 & 76.8 & \secondscore{98.2} & 96.3 & 92.9 & 97.7 & 78.5 & 78.6 & 54.2 & 49.5 & 56.8 & 52.1 & 85.6 & 53.2 & 76.3 \\
        ColQwen3.5~\cite{fayssecolpali} & 0.8B & \bestscore{88.0} & 56.1 & 90.9 & 78.7 & 97.2 & \secondscore{97.1} & 96.6 & \secondscore{97.8} & 77.3 & \bestscore{81.1} & 53.6 & 43.7 & \bestscore{81.6} & 51.0 & 86.1 & 57.5 & 77.9 \\
        \remcoGrayLabel{0.183\textwidth}{\textbf{\newmethod{}\textsuperscript{224}}} & 0.8B & 85.2 & 61.2 & \secondscore{91.7} & \secondscore{86.4} & 97.3 & 96.5 & \bestscore{96.8} & 97.5 & \secondscore{91.4} & 77.4 & \secondscore{58.9} & \secondscore{54.3} & \secondscore{69.1} & \bestscore{53.6} & \secondscore{88.1} & \bestscore{59.0} & \secondscore{79.8} \\
        \remcoGrayLabel{0.183\textwidth}{\textbf{\newmethod{}\textsuperscript{448}}} & 0.8B & \secondscore{87.1} & \bestscore{63.9} & \bestscore{92.6} & \bestscore{90.5} & \bestscore{98.9} & \bestscore{97.8} & \secondscore{96.7} & \bestscore{99.1} & \bestscore{93.3} & \secondscore{78.9} & \bestscore{59.7} & \bestscore{54.7} & 67.0 & \secondscore{53.3} & \bestscore{89.9} & \secondscore{58.7} & \bestscore{81.0} \\
        \midrule
        \multicolumn{19}{@{}l}{\textit{2B}} \\
        ColQwen3.5~\cite{fayssecolpali} & 2B & 87.6 & \bestscore{65.4}& 92.4 & 83.0 & 98.2 & 94.8 & 94.2 & \bestscore{99.3}& 81.3 & \bestscore{82.4}& 59.2 & 52.0 & 60.4 & 53.9 & 87.9 & 56.4 & 78.9 \\
        ColQwen2~\cite{fayssecolpali} & 2B & 88.0 & 61.5 & 92.5 & \bestscore{89.9}& \secondscore{99.0}& \bestscore{95.9}& 95.5 & 98.8 & 89.0 & \secondscore{82.2}& 56.3 & 52.5 & 60.4 & 50.6 & 89.2 & 55.0 & 79.4 \\
        \remcoGrayLabel{0.183\textwidth}{\textbf{\newmethod{}\textsuperscript{224}}} & 2B & \secondscore{88.4}& \secondscore{64.9}& \secondscore{92.9}& 87.8 & \bestscore{99.1}& 94.8 & \secondscore{96.7}& \bestscore{99.3}& \bestscore{93.6}& 78.7 & \bestscore{63.3}& \bestscore{59.0}& \secondscore{65.1}& \bestscore{59.1}& \secondscore{89.6}& \secondscore{61.6}& \secondscore{81.6} \\
        \remcoGrayLabel{0.183\textwidth}{\textbf{\newmethod{}\textsuperscript{448}}} & 2B & {\bestscore{89.0}} & {\secondscore{64.9}} & {\bestscore{93.5}} & {\secondscore{89.0}} & {98.7} & {\secondscore{95.5}} & {\bestscore{97.9}} & {\secondscore{99.1}} & {\secondscore{93.1}} & {79.5} & {\secondscore{62.3}} & {\secondscore{58.8}} & {\bestscore{73.2}} & {\secondscore{56.5}} & {\bestscore{90.0}} & {\bestscore{62.7}} & {\bestscore{82.2}} \\
        \midrule
        \multicolumn{19}{@{}l}{\textit{3B and 4B}} \\
        AnchorFold-Pali~\cite{zuo2026anchorfold} & 3B & 80.2 & 51.5 & 83.1 & 73.1 & 96.8 & 92.2 & 95.2 & 95.3 & 85.9 & 65.9 & 54.6 & 53.1 & 56.0 & 47.9 & 81.9 & 52.9 & 73.6 \\
        ColPali v1.3~\cite{fayssecolpali} & 3B & 83.1 & 59.0 & 85.3 & 76.5 & 96.3 & 94.5 & 95.8 & 97.4 & 87.2 & 70.6 & 56.5 & 55.6 & 57.3 & 50.5 & 84.6 & 55.0 & 76.1 \\
        PtM-Qwen2.5~\cite{yan2026sculpting} & 3B & 86.0 & 58.0 & 90.0 & 83.0 & 98.0 & 93.0 & 95.0 & 95.0 & 91.0 & 73.0 & 55.0 & 49.0 & 55.0 & 45.0 & 86.2 & 51.0 & 76.1 \\
        ColMate-Pali~\cite{masry2025colmate} & 3B & 83.7 & 57.5 & 84.2 & 79.8 & 98.4 & 94.2 & 95.3 & 96.7 & 87.7 & 74.1 & 59.3 & 53.4 & 62.8 & 54.1 & 85.1 & 57.4 & 77.2 \\
        \method{}~\cite{zhu2026mure} & 3B & 84.6 & 61.7 & 89.0 & 83.2 & 98.7 & 95.2 & 94.4 & 97.1 & 89.3 & 76.8 & 56.6 & 57.4 & 67.9 & 54.5 & 87.0 & 59.1 & 79.0 \\
        ColQwen3.5~\cite{fayssecolpali} & 4B & 90.0 & \bestscore{64.5}& 93.0 & 80.0 & 99.6& \secondscore{97.7}& 98.5& 98.4 & 78.5 & \bestscore{82.7}& 58.5 & 50.4 & 62.2 & 53.2 & 88.3 & 56.1 & 79.1 \\
        \mbox{AnchorFold-Qwen2.5~\cite{zuo2026anchorfold}} & 3B & 89.1 & 53.7 & 88.6 & 89.1 & 98.3 & 95.9 & \secondscore{98.9}& \secondscore{98.8}& 92.7& 79.7 & 59.7 & \secondscore{59.7}& 67.1 & 54.7 & 88.5 & 60.3& 80.4 \\
        ColQwen2.5-VL~\cite{fayssecolpali} & 3B & 89.2 & 63.2 & 92.4 & 87.3 & 99.6& 95.9 & 96.4 & 97.9 & 91.1 & 81.1 & 61.1& 57.4 & \secondscore{68.4}& \secondscore{56.5}& 89.4 & \secondscore{60.9}& 81.3 \\
        ColMate-Qwen2.5~\cite{masry2025colmate} & 3B & 90.2& 61.1 & \bestscore{93.7}& 90.2& 99.3 & 96.4 & 96.5 & 98.1 & 91.5 & \secondscore{81.9}& 60.3 & \bestscore{60.2}& \bestscore{68.9}& 52.1 & 89.9& 60.4& 81.5 \\
        \remcoGrayLabel{0.183\textwidth}{\textbf{\newmethod{}\textsuperscript{224}}} & 4B & \bestscore{90.8}& \secondscore{63.6}& 93.0& \bestscore{92.7}& \bestscore{100.0}& \bestscore{97.8}& 98.0& 98.5 & \secondscore{93.6}& 78.9 & \secondscore{62.5}& 52.8 & 64.6 & 55.0& \secondscore{90.7}& 58.7 & \secondscore{81.6} \\
        \remcoGrayLabel{0.183\textwidth}{\textbf{\newmethod{}\textsuperscript{448}}} & 4B & \secondscore{90.3} & 63.5 & \secondscore{93.6} & \secondscore{92.4} & \secondscore{99.9} & 96.8 & \bestscore{99.6} & \bestscore{99.2} & \bestscore{95.8} & 81.6 & \bestscore{62.7} & 58.0 & 64.1 & \bestscore{60.4} & \bestscore{91.3} & \bestscore{61.3} & \bestscore{82.7} \\
        \bottomrule
    \end{tabular*}
\end{table*}
\endgroup

\begingroup
\color{black}
\begin{table*}[!t]
    \color{black}
    \centering
    \caption{Retrieval Performance on ViDoRe V3 (NDCG@10). Avg. is the 8-task mean. Superscripts denote target-token budgets. Bold/underline mark the best/second-best distinct available scores per parameter group}
    \label{tab:main_results_v3}
    \fontsize{8.25}{9.55}\selectfont
    \setlength{\tabcolsep}{0.35pt}
    \renewcommand{\arraystretch}{1.02}
    \begin{tabular*}{\textwidth}{@{\extracolsep{\fill}}>{\raggedright\arraybackslash}m{0.195\textwidth}
        >{\centering\arraybackslash}m{26pt}
        >{\centering\arraybackslash}m{35pt}
        >{\centering\arraybackslash}m{33pt}
        *{2}{>{\centering\arraybackslash}m{35pt}}
        >{\centering\arraybackslash}m{40pt}
        >{\centering\arraybackslash}m{36pt}
        >{\centering\arraybackslash}m{53pt}
        >{\centering\arraybackslash}m{33pt}
        >{\centering\arraybackslash}m{32pt}@{}}
        \toprule
        \textbf{Model} & {\fontsize{7.5}{8.0}\selectfont\textbf{Params}} &
        {\fontsize{7.5}{8.0}\selectfont\shortstack{Computer\\Science}} & {\fontsize{7.5}{8.0}\selectfont Energy} &
        {\fontsize{7.5}{8.0}\selectfont\shortstack{Finance\\English}} & {\fontsize{7.5}{8.0}\selectfont\shortstack{Finance\\French}} &
        {\fontsize{7.5}{8.0}\selectfont\shortstack{Human\\Resources}} & {\fontsize{7.5}{8.0}\selectfont Industrial} &
        {\fontsize{7.5}{8.0}\selectfont Pharmaceuticals} & {\fontsize{7.5}{8.0}\selectfont Physics} & \textbf{Avg.} \\
        \midrule
        \multicolumn{11}{@{}l}{\textit{0.8B}} \\
        ColQwen3.5~\cite{fayssecolpali} & 0.8B & 62.6 & 54.1 & 47.9 & \secondscore{35.1} & 36.5 & 32.2 & 50.8 & 41.9 & 45.1 \\
        \remcoGrayLabel{0.195\textwidth}{\textbf{\newmethod{}\textsuperscript{224}}} & 0.8B & \secondscore{67.0} & \secondscore{55.5} & \secondscore{50.9} & 33.3 & \secondscore{47.8} & \secondscore{35.6} & \secondscore{56.0} & \secondscore{45.9} & \secondscore{49.0} \\
        \remcoGrayLabel{0.195\textwidth}{\textbf{\newmethod{}\textsuperscript{448}}} & 0.8B & \bestscore{69.1} & \bestscore{57.7} & \bestscore{53.7} & \bestscore{35.4} & \bestscore{49.3} & \bestscore{37.7} & \bestscore{58.9} & \bestscore{46.1} & \bestscore{51.0} \\
        \midrule
        \multicolumn{11}{@{}l}{\textit{2B}} \\
        ColQwen2~\cite{fayssecolpali} & 2B & 68.6 & 48.8 & 39.0 & 20.0 & 45.1 & 38.3 & 52.2 & 41.6 & 44.2 \\
        ColQwen3.5~\cite{fayssecolpali} & 2B & 68.5 & 57.8 & 47.9 & 37.9 & 43.5 & 40.2 & 55.4 & 44.8 & 49.5 \\
        \remcoGrayLabel{0.195\textwidth}{\textbf{\newmethod{}\textsuperscript{224}}} & 2B & \secondscore{71.4}& \secondscore{59.2}& \secondscore{52.9}& \secondscore{40.0}& \secondscore{53.2}& \secondscore{42.5}& \secondscore{58.1}& \bestscore{47.4}& \secondscore{53.1} \\
        \remcoGrayLabel{0.195\textwidth}{\textbf{\newmethod{}\textsuperscript{448}}} & 2B & {\bestscore{71.7}} & {\bestscore{60.3}} & {\bestscore{57.9}} & {\bestscore{40.3}} & {\bestscore{53.4}} & {\bestscore{43.3}} & {\bestscore{60.0}} & {\secondscore{46.9}} & {\bestscore{54.2}} \\
        \midrule
        \multicolumn{11}{@{}l}{\textit{3B and 4B}} \\
        ColPali v1.3~\cite{fayssecolpali} & 3B & 65.3 & 47.1 & 34.4 & 21.8 & 44.8 & 35.6 & 53.1 & 41.7 & 43.0 \\
        ColQwen3.5~\cite{fayssecolpali} & 4B & 68.9 & 60.7& 51.9 & 40.5& 46.0 & 43.8& 56.4 & 45.2 & 51.7 \\
        ColQwen2.5~\cite{fayssecolpali} & 3B & 72.3& 59.7 & 52.3& 39.1 & 51.2& 41.3 & 57.9& 45.9& 52.5 \\
        \remcoGrayLabel{0.195\textwidth}{\textbf{\newmethod{}\textsuperscript{224}}} & 4B & \secondscore{73.9}& \secondscore{63.7}& \secondscore{56.1}& \secondscore{44.8}& \secondscore{53.2}& \secondscore{44.3}& \secondscore{61.1}& \secondscore{47.7}& \secondscore{55.6} \\
        \remcoGrayLabel{0.195\textwidth}{\textbf{\newmethod{}\textsuperscript{448}}} & 4B & \bestscore{74.8} & \bestscore{64.2} & \bestscore{57.5} & \bestscore{46.6} & \bestscore{56.7} & \bestscore{45.2} & \bestscore{63.1} & \bestscore{49.3} & \bestscore{57.2} \\
        \bottomrule
    \end{tabular*}
\end{table*}

\section{{Experiments}}
{We present the ViDoRe V1/V2/V3 setup and results, then analyze granularity, nested prefixes, and deployment costs before conducting component and token-budget ablations.}
\subsection{{Experimental Setup}}
\subsubsection{{Datasets}}
\noindent{\textbf{Training Data.} For supervised fine-tuning, we use the official ViDoRe training split, comprising 118k query--page pairs~\cite{fayssecolpali}. \textbf{Evaluation Data.} We evaluate on {10} in-domain tasks from \textbf{ViDoRe V1}~\cite{fayssecolpali}, {{4}} out-of-domain tasks from \textbf{ViDoRe V2}~\cite{mace2025vidorebenchmarkv2raising},} and {8} public long-document domains from \textbf{ViDoRe V3}~\cite{loison2026vidorev3}, also used for out-of-domain (OOD) evaluation. We report task-level scores and benchmark averages, combining ViDoRe V1 and ViDoRe V2 for the overall Avg. and reporting ViDoRe V3 separately.

\subsubsection{{Compared Methods}}
{We compare \newmethod{} with VLM-based VDR models, including ColPali v1.3~\cite{fayssecolpali}, ColQwen2~\cite{fayssecolpali}, ColQwen2.5~\cite{fayssecolpali}, ColMate~\cite{masry2025colmate}, Hydra~\cite{georgiou2026hydra}, \method{}~\cite{zhu2026mure}, AnchorFold~\cite{zuo2026anchorfold}, and PtM-Qwen2.5~\cite{yan2026sculpting}.
We construct the ColQwen3.5 baselines by applying the ColPali late-interaction retrieval framework~\cite{fayssecolpali} to Qwen3.5 backbones and fine-tuning on the same ColPali query--page pairs used to train \newmethod{}.\footnote{\raggedright\hangindent=1.43em\relax \url{https://huggingface.co/Qwen/Qwen3.5-0.8B}, \url{https://huggingface.co/Qwen/Qwen3.5-2B}, and \url{https://huggingface.co/Qwen/Qwen3.5-4B}.}
These same-backbone baselines are used for deployment-cost comparisons.
Table~\ref{tab:main_results_v1v2} uses ColPali v1.3 results from Token Pooling~\cite{clavie2026tokenpooling}, ColQwen2 results from Llama Nemoretriever Colembed~\cite{xu2025nemoretriever}, and ColQwen2.5 results from ColMate~\cite{masry2025colmate}. Table~\ref{tab:main_results_v3} uses their results from ViDoRe V3~\cite{loison2026vidorev3}.
Results are grouped by nominal backbone size (Params), with a shared 3B/4B group.}

\subsubsection{{Evaluation Metrics}}
{Following the official protocol, we report Normalized Discounted Cumulative Gain at rank 5 (NDCG@5) for ViDoRe V1 and ViDoRe V2,} and NDCG@10 for ViDoRe V3.
{We average task-level scores equally within each benchmark.}
The combined Avg. weights the ViDoRe V1 and ViDoRe V2 averages by their {10} and {4} tasks, respectively, equivalent to averaging all 14 task-level scores.
ViDoRe V3 is reported separately as the average over its {8} public tasks because its ranking cutoff differs.

\begin{table*}[!t]
    \color{black}
    \centering
    \caption{Deployment Costs (ViDoRe V3 Computer Science) and Retrieval Effectiveness (ViDoRe V1/V2). \mbox{$\Delta$ denotes the \newmethod{}/ColQwen3.5 ratio}}
    \label{tab:infra_efficiency}
    \footnotesize
    \newlength{\inframethodlabelwidth}
    \settowidth{\inframethodlabelwidth}{ColQwen3.5}
    \newcommand{\infraratio}[1]{\ensuremath{#1\times}}
    \setlength{\tabcolsep}{\dimexpr 0.065\textwidth/16\relax}
    \renewcommand{\arraystretch}{1.15}
    \begin{tabular}{@{}
        >{\raggedright\arraybackslash}m{0.122\textwidth}
        >{\centering\arraybackslash}m{0.080\textwidth}
        >{\centering\arraybackslash}m{0.090\textwidth}
        >{\centering\arraybackslash}m{0.103\textwidth}
        >{\centering\arraybackslash}m{0.124\textwidth}
        >{\centering\arraybackslash}m{0.107\textwidth}
        >{\centering\arraybackslash}m{0.087\textwidth}
        >{\centering\arraybackslash}m{0.080\textwidth}
        >{\centering\arraybackslash}m{0.142\textwidth}@{}}
        \toprule
        & & \multicolumn{2}{c}{\textbf{Representation}} & \textbf{Offline} & \multicolumn{3}{c}{\textbf{Online}} & {\textbf{Effectiveness}} \\
        \cmidrule(lr){3-4} \cmidrule(lr){5-5} \cmidrule(lr){6-8} \cmidrule(lr){9-9}
        {\scriptsize\textbf{Method}} &
        {\scriptsize\shortstack{\textbf{Params}\\(B)}} &
        {\scriptsize\shortstack{\textbf{Target}\\\textbf{Tokens}\\{\fontsize{6.7}{7.6}\selectfont(tokens/page)}}} &
        {\scriptsize\shortstack{\textbf{Index}\\\textbf{Memory}\\(KiB/page)}} &
        {\scriptsize\shortstack{\textbf{Document}\\\textbf{Encoding}\\(ms/page)}} &
        {\scriptsize\shortstack{\textbf{Query}\\\textbf{Encoding}\\(ms/query)}} &
        {\scriptsize\shortstack{\textbf{Scoring}\\(ms/query)}} &
        {\scriptsize\shortstack{\textbf{Total}\\(ms/query)}} &
        {\scriptsize{\textbf{NDCG@5 (\%)}}} \\
        \midrule
        ColQwen3.5~\cite{fayssecolpali} & 0.8 & 1008.0 & 252.0 & 147.9 & 42.5 & 69.6 & 112.2  & {77.9} \\
        \newmethod{} & 0.8 & 224.0 & 56.0 & 932.4 & 42.1 & 35.9 & 78.0  & {79.8} \\
        \makebox[\inframethodlabelwidth][c]{$\Delta$} & - & \infraratio{0.22} & \infraratio{0.22} & \infraratio{6.30} & \infraratio{0.99} & \infraratio{0.52} & \infraratio{0.70}  & {\infraratio{1.02}} \\
        \midrule
        ColQwen3.5~\cite{fayssecolpali} & 2 & 1008.0 & 252.0 & 162.7 & 41.8 & 65.8 & 107.6  & {78.9} \\
        \newmethod{} & 2 & 224.0 & 56.0 & 1141.4 & 42.6 & 35.8 & 78.4  & {81.6} \\
        \makebox[\inframethodlabelwidth][c]{$\Delta$} & - & \infraratio{0.22} & \infraratio{0.22} & \infraratio{7.02} & \infraratio{1.02} & \infraratio{0.54} & \infraratio{0.73}  & {\infraratio{1.03}} \\
        \midrule
        ColQwen3.5~\cite{fayssecolpali} & 4 & 1008.0 & 252.0 & 186.8 & 54.2 & 66.3 & 120.6  & {79.1} \\
        \newmethod{} & 4 & 224.0 & 56.0 & 1364.6 & 55.1 & 35.3 & 90.3  & {81.6} \\
        \makebox[\inframethodlabelwidth][c]{$\Delta$} & - & \infraratio{0.22} & \infraratio{0.22} & \infraratio{7.31} & \infraratio{1.02} & \infraratio{0.53} & \infraratio{0.75}  & {\infraratio{1.03}} \\
        \bottomrule
    \end{tabular}
\end{table*}

\subsubsection{{Implementation Details}}
For \newmethod{}, we fine-tune the 0.8B, 2B, and 4B ColQwen3.5 language backbones with {LoRA} ({$r=\alpha=32$}, dropout $0.05$), freeze the vision encoder, and jointly train the retrieval projection and learnable {query and target tokens}.
Training uses AdamW for {2 epochs}, with {learning rate $5\times10^{-5}$}, cosine decay, 2.5\% warmup, contrastive temperature $0.03$, and seed 42.
We supplement in-batch negatives with 1 hard negative sampled uniformly from the top-10 pool released with Nomic Embed Multimodal~\cite{nomic2025multimodal}.
{Retrieval embeddings have dimension} 128, with at most 1024 visual tokens per crop.
{Grids $g_1=1\times1$, $g_2=1\times2$, and $g_3=2\times2$} use 64, 128, and 256 {learnable target tokens}, respectively, at all 3 backbone scales, {producing nested target-token prefixes of lengths} 64, 192, and 448.
All main models use 8 {query tokens}.
At inference, we apply training-free token dehomogenization using {Query Whitening} with strength $0.3$ and ridge $0.1$, and {Target-Group Residual Updates} with coefficient $0.05$.
Each GPU processes 20 queries per step, yielding a global batch size of 160 across 8 NVIDIA A100 GPUs without gradient accumulation. We gather positive pages across GPUs and use the other queries' positive pages as in-batch negatives.

\begin{figure*}[!t]
    \color{black}
    \centering
    \subfloat[ViDoRe V1\label{fig:granularity_contribution_v1}]{\includegraphics[width=0.485\textwidth]{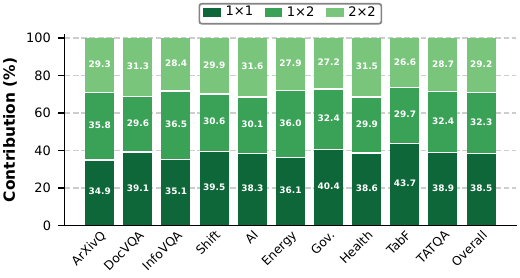}}
    \hfill
    \subfloat[ViDoRe V2 and V3\label{fig:granularity_contribution_v23}]{\includegraphics[width=0.485\textwidth]{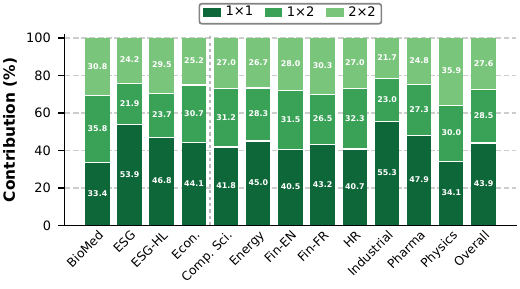}}
    \caption{Performance of target-token groups in MaxSim matching for \newmethod{}-0.8B. Budget-corrected MaxSim contribution density is reported across (a) the 10 ViDoRe V1 tasks and (b) the 4 ViDoRe V2 and 8 ViDoRe V3 tasks. Groups correspond to $1\times1$, $1\times2$, and $2\times2$ views. In (b), the dashed separator divides V2 from V3. Overall denotes the corresponding macro-average.}
    \label{fig:granularity_contribution}
\end{figure*}

\subsection{{Main Results}}
The main \newmethod{} configuration uses 8 query tokens and 448 target tokens at 0.8B, 2B, and 4B. Within each parameter group, \newmethod{} refers to this configuration unless specified otherwise. We train the 224-token variants separately for lower-budget comparisons. The nested-prefix analysis evaluates multiple prefix lengths from a single trained model at each scale.
{For each retrieval metric, we compare against the strongest baseline reported in the corresponding parameter group of Table~\ref{tab:main_results_v1v2} or~\ref{tab:main_results_v3}.}
Tables~\ref{tab:main_results_v1v2} and~\ref{tab:main_results_v3} report mean NDCG@5 over the 14 V1/V2 tasks and mean NDCG@10 over the 8 V3 tasks, respectively. Table~\ref{tab:infra_efficiency} pairs each configuration's V1/V2 mean with its storage and latency on V3 Computer Science.

We observe:
1) \textbf{Comparisons with the strongest reported baselines.}
At 4B, the 448-token \newmethod{} improves average NDCG@5 on V1+V2 by 1.2 points over ColMate-Qwen2.5 and average NDCG@10 on V3 by 4.7 points over ColQwen2.5, the strongest baselines within its parameter group.
These gains support combining multi-resolution evidence and direct retrieval supervision for compact matching.
2) \textbf{In-domain and out-of-domain generalization.}
The 4B model gains 1.4 points over ColMate-Qwen2.5 on in-domain V1 and 0.4 points over ColQwen2.5 on out-of-domain V2.
On TabFQuAD, it gains 3.1 points over AnchorFold-Qwen2.5.
Regional crops present fine textual and visual cues at larger scales while whole-page views retain their context.
The gains support learning transferable matching evidence from complementary global and local views.
3)\nopagebreak[4] \textbf{\newmethod{} achieves stronger retrieval with lower storage costs.}\nopagebreak[4]
The 4B 224-token variant improves V1+V2 by 0.1 point over ColMate-Qwen2.5 and V3 by 3.1 points over ColQwen2.5.
Relative to same-backbone ColQwen3.5, it requires 22.2\% of the per-page embedding payload and incurs 75\% of the online inference latency (Table~\ref{tab:infra_efficiency}).
These results support stronger retrieval with lower storage and online inference costs.
4)~\textbf{Retrieval effectiveness at different target-token budgets.}
{The separately trained 224- and 448-token variants share the same sampling grids and 8 query tokens.
Increasing the target-token budget improves the V1+V2 and V3 averages at all 3 backbone scales.}
Additional target tokens expand the matching pool, {with task-dependent retrieval gains.}

\subsection{{In-Depth Analysis}}
The analyses use lower-budget variants with 8 query tokens and 224 target tokens, trained separately from the main configuration.
Groups contain 32, 64, and 128 target tokens, yielding nested 32-, 96-, and 224-token prefixes.

\subsubsection{{Performance Analysis of Granularity Contributions}}

To examine granularity contributions, Fig.~\ref{fig:granularity_contribution} reports budget-corrected MaxSim attribution for \newmethod{}-0.8B across ViDoRe V1, V2, and V3.
We sample up to 100 queries per task with seed 42 and select each query's highest-scoring relevant page.
We attribute each MaxSim term to its winning {target-token group}, normalize contributions per query, and divide task-level means by group budgets before renormalization.
We observe: 1) \textbf{Coarse-grained target tokens provide strong matching evidence.}
The $1\times1$ group leads in 18 of 22 tasks, with 41.4\% mean corrected density, averaging 38.5\% on V1, 44.6\% on V2, and 43.6\% on V3.
Its densities reach 53.9\% on ESG Reports and 55.3\% on Industrial, consistent with the intact page's role in preserving links between explanatory text, tables, indicators, and illustrations.
2) \textbf{Finer-grained target tokens support task-specific local matching.}
The $1\times2$ group leads on Biomedical Lectures at 35.8\%, while $2\times2$ leads on Physics at 35.9\%.
Across tasks, the intermediate and finest groups have mean corrected densities of 30.2\% and 28.3\%, respectively.
Regional crops present enlarged diagrams, flowcharts, and formulas, providing target tokens with inputs containing small labels and symbols.
These results support complementary global and local evidence.

\subsubsection{Performance Analysis of Nested Target-Token Prefixes}
\begin{figure*}[!t]
    \color{black}
    \centering
    \subfloat[0.8B\label{fig:prefix_quality_08b}]{\includegraphics[width=0.32\textwidth]{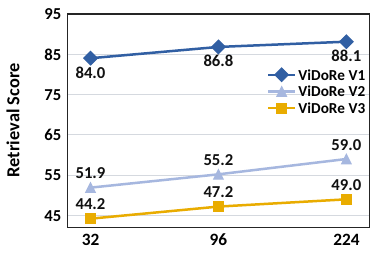}}
    \hfil
    \subfloat[2B\label{fig:prefix_quality_2b}]{\includegraphics[width=0.32\textwidth]{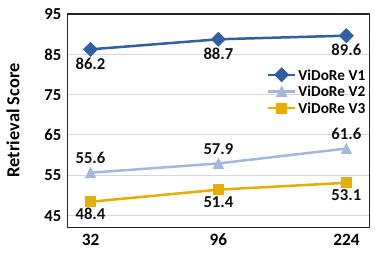}}
    \hfil
    \subfloat[4B\label{fig:prefix_quality_4b}]{\includegraphics[width=0.32\textwidth]{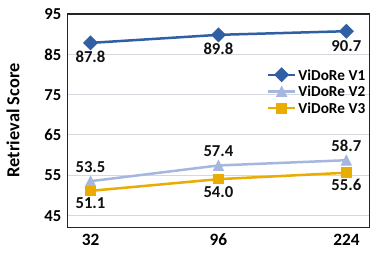}}
    \caption{Performance of nested target-token prefixes for 0.8B, 2B, and 4B \newmethod{}. At each scale, we evaluate 32-, 96-, and 224-token prefixes from a single RMRL-trained model with 8 query tokens, without retraining. ViDoRe V1/V2 use NDCG@5, and ViDoRe V3 uses NDCG@10.}
    \label{fig:prefix_quality}
\end{figure*}

To assess budget flexibility, Fig.~\ref{fig:prefix_quality} evaluates {0.8B, 2B, and 4B \newmethod{} models}.
We retain prefixes with 32, 96, and 224 {target tokens}, successively including target-token groups from $1\times1$, $1\times2$, and $2\times2$ views while fixing the query representation and inference procedure.
The mean benchmark score is the unweighted average of the ViDoRe V1, V2, and V3 scores.
We observe: 1) \textbf{Compact prefixes retain substantial retrieval effectiveness.}
Using 32 {target tokens} reduces the stored {embedding payload} by 85.7\% {at all 3 scales.
At 4B, the 32-token prefix retains about 94\% of the full 224-token representation's mean benchmark score.}
RMRL directly supervises this coarse prefix, aligning its compact representation with the retrieval objective.
{The 4B 32-token prefix also approaches the 0.8B 224-token representation's mean score, suggesting that backbone capacity can partly compensate for compression under a limited output budget.}
2) \textbf{Finer-grained extensions progressively improve retrieval effectiveness.}
Both extensions improve all 3 benchmarks.
{For 0.8B,} adding the $1\times2$ group raises the mean benchmark score by 3.0 points, and including $2\times2$ brings another 2.3 points.
{On the 0.8B model,} expanding from 32 to 224 {target tokens} gains 7.1 points on V2, exceeding the 4.1 points on V1 and 4.8 points on V3, indicating that the benefit of longer prefixes varies across document domains.
Longer prefixes improve retrieval by expanding capacity and granularity coverage, at the cost of additional storage.

\newcommand{\ablationheader}[1]{\mbox{\fontsize{7.0}{8.0}\selectfont\bfseries #1}}
\begin{table*}[!t]
    \color{black}
    \centering
    \begin{minipage}[t]{\columnwidth}
    \centering
    \caption{Ablation of \newmethod{} Components. ViDoRe V1/V2 use NDCG@5, and V3 uses NDCG@10. Avg. is the 14-task V1/V2 mean. $\oplus$ marks cumulative additions}
    \label{tab:additive_components}
    \vspace{9.55pt}
    \footnotesize
    \setlength{\tabcolsep}{1.5pt}
    \renewcommand{\arraystretch}{1.28}
    \begin{tabular}{@{}
        >{\raggedright\arraybackslash}m{\dimexpr\columnwidth-113.5pt\relax}
        >{\centering\arraybackslash}m{22.5pt}*{4}{>{\centering\arraybackslash}m{19pt}}@{}}
        \toprule
        \ablationheader{Configuration} & \ablationheader{Tokens} & \ablationheader{V1} & \ablationheader{V2} & \ablationheader{V3} & \ablationheader{Avg.} \\
        \midrule
        ColQwen3.5~\cite{fayssecolpali} & 1024 & 86.1 & 57.5 & 45.1 & 77.9 \\
        \setlength{\leftskip}{4pt}$\oplus$ Multi-Resolution Encoding & 7168 & 90.2 & 61.2 & 51.2 & 81.9 \\
        \setlength{\leftskip}{8pt}$\oplus$ Learnable Target Tokens & 224 & 87.0 & 52.0 & 42.2 & 77.0 \\
        \setlength{\leftskip}{12pt}$\oplus$ Learnable Query Tokens & 224 & 87.5 & 57.1 & 47.1 & 78.8 \\
        \setlength{\leftskip}{16pt}$\oplus$ Dehomogenization & 224 & 88.1 & 59.0 & 49.0 & 79.8 \\
        \bottomrule
    \end{tabular}
    \end{minipage}\hfill
    \begin{minipage}[t]{\columnwidth}
    \centering
    \caption{Comparison of Compression Strategies. ViDoRe V1/V2 use NDCG@5, and V3 uses NDCG@10. Avg. is the 14-task V1/V2 mean. Latency denotes end-to-end document encoding (ms/page)}
    \label{tab:compression_strategies}
    \footnotesize
    \setlength{\tabcolsep}{1.5pt}
    \renewcommand{\arraystretch}{1.536}
    \arrayrulecolor{black}
    \begin{tabular}{@{}
        >{\raggedright\arraybackslash}m{\dimexpr\columnwidth-186pt\relax}
        *{6}{>{\centering\arraybackslash}m{28pt}}@{}}
        \toprule
        \ablationheader{Strategy} & \ablationheader{Tokens} & \ablationheader{Latency} & \ablationheader{V1} & \ablationheader{V2} & \ablationheader{V3} & \ablationheader{Avg.} \\
        \midrule
        HAC & 224 & 2078.3 & \textbf{88.8} & 55.0 & \textbf{49.5} & 79.1 \\
        K-Means & 224 & 1017.7 & 88.6 & 56.5 & 49.0 & 79.4 \\
        1D Pooling & 224 & \textbf{862.5} & 81.3 & 41.4 & 34.4 & 69.9 \\
        \remcoGrayLabel{\dimexpr\columnwidth-186pt\relax}{\textbf{Ours}} & 224 & 932.4 & 88.1 & \textbf{59.0} & 49.0 & \textbf{79.8} \\
        \bottomrule
    \end{tabular}
    \arrayrulecolor{black}
    \end{minipage}
\end{table*}

\subsubsection{{Performance Analysis of Storage and Time Costs}}
{To analyze storage and inference costs, we compare \newmethod{} with ColQwen3.5 at matched 0.8B, 2B, and 4B scales on the full ViDoRe V3 Computer Science task (1,290 queries and 1,360 pages).}
In Table~\ref{tab:infra_efficiency}, Index Memory includes only the BF16 embedding vectors stored per page.
We measure mean wall-clock encoding and scoring latencies on a single NVIDIA A100 (80 GB) with an encoding batch size of 1.
Timings include preprocessing, transfers, and token dehomogenization.
Online Total sums query-encoding and full-corpus scoring means from separate passes, excluding ranking.
We observe: 1)~\textbf{Compact target tokens reduce storage.}
{Across these scales, \newmethod{} reduces embedding payload from 252.0 to 56.0 KiB, saving 77.8\% at each scale.}
2) \textbf{{Compact representations lower online inference costs.}}
{At 4B, Online Total decreases from 120.6 to 90.3 ms per query. Query-encoding costs remain comparable.}
{GPU-resident scoring takes approximately 8 ms per query for both methods, suggesting that compact embeddings reduce preparation and transfer overhead during online retrieval.}
3) \textbf{{Document encoding incurs higher offline costs.}}
{At 4B, \newmethod{}'s per-page document-encoding time is 7.31 times that of ColQwen3.5.}
{Encoding multiple views and fusing their visual tokens increase offline processing time.}
{\newmethod{} trades higher offline encoding costs for stronger retrieval with lower storage and online inference costs.}

\subsection{{Ablation Study}}

\subsubsection{Ablation on Sampling and Learnable Tokens}

\begingroup
\color{black}
\begin{table*}[!t]
    \color{black}
    \centering
    \caption{Inference-Time Token Dehomogenization (ViDoRe V1/V2: NDCG@5). Avg. is the 14-task mean. Whitening and Residual denote Query Whitening and Target-Group Residual Updates, respectively. w/o marks removed components}
    \label{tab:spectral_group_v1v2}
    \fontsize{7.8}{9.55}\selectfont
    \setlength{\tabcolsep}{0.35pt}
    \renewcommand{\arraystretch}{1.03}
    \begin{tabular*}{\textwidth}{@{\extracolsep{\fill}}>{\raggedright\arraybackslash}m{0.145\textwidth}
        >{\centering\arraybackslash}m{23.05pt}
        *{3}{>{\centering\arraybackslash}m{17.95pt}}
        >{\centering\arraybackslash}m{19.55pt}
        >{\centering\arraybackslash}m{18.85pt}
        >{\centering\arraybackslash}m{20.35pt}
        >{\centering\arraybackslash}m{22.55pt}
        >{\centering\arraybackslash}m{20.75pt}
        >{\centering\arraybackslash}m{18.85pt}
        >{\centering\arraybackslash}m{17.75pt}
        >{\centering\arraybackslash}m{31.35pt}
        >{\centering\arraybackslash}m{21.45pt}
        >{\centering\arraybackslash}m{26.25pt}
        >{\centering\arraybackslash}m{30.55pt}
        *{3}{>{\centering\arraybackslash}m{17.65pt}}@{}}
        \toprule
        & & \multicolumn{10}{c}{\textbf{ViDoRe V1}} & \multicolumn{4}{c}{\textbf{ViDoRe V2}} & \multicolumn{3}{c}{\textbf{Average}} \\
        \cmidrule(lr){3-12} \cmidrule(lr){13-16} \cmidrule(l){17-19}
        \textbf{Variant} & {\fontsize{6.55}{8.0}\selectfont\textbf{Params}} &
        {\fontsize{6.55}{8.0}\selectfont\shortstack{ArXiv\\QA}} & {\fontsize{6.55}{8.0}\selectfont\shortstack{Doc\\VQA}} &
        {\fontsize{6.55}{8.0}\selectfont\shortstack{Info\\VQA}} & {\fontsize{6.55}{8.0}\selectfont\shortstack{Shift\\Project}} &
        {\fontsize{6.55}{8.0}\selectfont AI} & {\fontsize{6.55}{8.0}\selectfont Energy} &
        {\fontsize{6.55}{8.0}\selectfont\shortstack{Govern-\\ment}} & {\fontsize{6.55}{8.0}\selectfont\shortstack{Health-\\care}} &
        {\fontsize{6.55}{8.0}\selectfont\shortstack{TabF\\QuAD}} & {\fontsize{6.55}{8.0}\selectfont\shortstack{TAT-\\DQA}} &
        {\fontsize{6.55}{8.0}\selectfont\shortstack{Biomedical\\Lectures}} &
        {\fontsize{6.55}{8.0}\selectfont\shortstack{ESG\\Reports}} & {\fontsize{6.55}{8.0}\selectfont\shortstack{ESG\\(Human)}} &
        {\fontsize{6.55}{8.0}\selectfont\shortstack{Economics\\Reports}} & \textbf{V1} & \textbf{V2} & \textbf{Avg.} \\
        \midrule
        \remcoGrayLabel{0.145\textwidth}{\textbf{\newmethod{}}} & 0.8B & 85.2 & 61.2 & 91.7 & 86.4 & 97.3 & 96.5 & 96.8 & 97.5 & 91.4 & 77.4 & 58.9 & 54.3 & 69.1 & 53.6 & 88.1 & 59.0 & 79.8 \\
        \hspace*{1em}w/o Residual & 0.8B & 84.6 & 60.3 & 91.3 & 85.4 & 97.5 & 96.3 & 96.3 & 97.0 & 90.9 & 76.5 & 58.5 & 51.1 & 68.7 & 53.3 & 87.6 & 57.9 & 79.1 \\
        \hspace*{1em}w/o Whitening & 0.8B & 83.8 & 60.9 & 91.6 & 82.8 & 98.2 & 96.2 & 96.9 & 97.2 & 90.1 & 77.1 & 55.7 & 48.5 & 66.6 & 51.5 & 87.5 & 55.6 & 78.4 \\
        \hspace*{1em}w/o both & 0.8B & 84.8 & 60.7 & 92.4 & 81.2 & 98.8 & 96.3 & 96.4 & 96.9 & 90.5 & 76.7 & 56.2 & 53.2 & 68.3 & 50.7 & 87.5 & 57.1 & 78.8 \\
        \midrule
        \remcoGrayLabel{0.145\textwidth}{\textbf{\newmethod{}}} & 2B & 88.4 & 64.9 & 92.9 & 87.8 & 99.1 & 94.8 & 96.7 & 99.3 & 93.6 & 78.7 & 63.3 & 59.0 & 65.1 & 59.1 & 89.6 & 61.6 & 81.6 \\
        \hspace*{1em}w/o Residual & 2B & 87.8 & 64.4 & 92.5 & 87.6 & 98.6 & 93.9 & 96.5 & 98.5 & 93.1 & 78.2 & 62.9 & 55.3 & 65.8 & 58.6 & 89.1 & 60.7 & 81.0 \\
        \hspace*{1em}w/o Whitening & 2B & 87.6 & 64.3 & 92.4 & 87.2 & 98.6 & 94.6 & 96.5 & 98.8 & 91.5 & 78.8 & 61.6 & 51.9 & 60.8 & 57.6 & 89.0 & 58.0 & 80.1 \\
        \hspace*{1em}w/o both & 2B & 87.5 & 64.3 & 92.4 & 87.5 & 98.6 & 94.6 & 96.5 & 99.1 & 91.6 & 78.7 & 61.6 & 55.7 & 61.4 & 57.9 & 89.1 & 59.2 & 80.5 \\
        \midrule
        \remcoGrayLabel{0.145\textwidth}{\textbf{\newmethod{}}} & 4B & 90.8 & 63.6 & 93.0 & 92.7 & 100.0 & 97.8 & 98.0 & 98.5 & 93.6 & 78.9 & 62.5 & 52.8 & 64.6 & 55.0 & 90.7 & 58.7 & 81.6 \\
        \hspace*{1em}w/o Residual & 4B & 90.2 & 62.7 & 92.4 & 91.4 & 100.0 & 97.1 & 97.5 & 98.0 & 93.3 & 78.4 & 62.2 & 49.1 & 64.2 & 54.7 & 90.1 & 57.5 & 80.8 \\
        \hspace*{1em}w/o Whitening & 4B & 89.9 & 62.5 & 92.4 & 88.5 & 99.6 & 97.3 & 97.5 & 98.5 & 91.8 & 78.6 & 61.5 & 48.5 & 61.3 & 51.9 & 89.7 & 55.8 & 80.0 \\
        \hspace*{1em}w/o both & 4B & 89.8 & 62.5 & 92.4 & 88.9 & 99.6 & 97.6 & 97.5 & 98.9 & 91.7 & 78.4 & 61.7 & 51.7 & 61.3 & 52.2 & 89.7 & 56.7 & 80.3 \\
        \bottomrule
    \end{tabular*}
\end{table*}

\begin{table*}[!t]
    \color{black}
    \centering
    \caption{Inference-Time Token Dehomogenization (ViDoRe V3: NDCG@10). Avg. is the 8-task mean. Whitening and Residual denote Query Whitening and Target-Group Residual Updates, respectively. w/o marks removed components}
    \label{tab:spectral_group_v3}
    \fontsize{8.25}{9.55}\selectfont
    \setlength{\tabcolsep}{0.35pt}
    \renewcommand{\arraystretch}{1.03}
    \begin{tabular*}{\textwidth}{@{\extracolsep{\fill}}>{\raggedright\arraybackslash}m{0.145\textwidth}
        >{\centering\arraybackslash}m{26pt}
        >{\centering\arraybackslash}m{35pt}
        >{\centering\arraybackslash}m{33pt}
        *{2}{>{\centering\arraybackslash}m{35pt}}
        >{\centering\arraybackslash}m{40pt}
        >{\centering\arraybackslash}m{36pt}
        >{\centering\arraybackslash}m{53pt}
        >{\centering\arraybackslash}m{33pt}
        >{\centering\arraybackslash}m{32pt}@{}}
        \toprule
        \textbf{Variant} & {\fontsize{7.5}{8.0}\selectfont\textbf{Params}} &
        {\fontsize{7.5}{8.0}\selectfont\shortstack{Computer\\Science}} & {\fontsize{7.5}{8.0}\selectfont Energy} &
        {\fontsize{7.5}{8.0}\selectfont\shortstack{Finance\\English}} & {\fontsize{7.5}{8.0}\selectfont\shortstack{Finance\\French}} &
        {\fontsize{7.5}{8.0}\selectfont\shortstack{Human\\Resources}} & {\fontsize{7.5}{8.0}\selectfont Industrial} &
        {\fontsize{7.5}{8.0}\selectfont Pharmaceuticals} & {\fontsize{7.5}{8.0}\selectfont Physics} & \textbf{Avg.} \\
        \midrule
        \remcoGrayLabel{0.145\textwidth}{\textbf{\newmethod{}}} & 0.8B & 67.0 & 55.5 & 50.9 & 33.3 & 47.8 & 35.6 & 56.0 & 45.9 & 49.0 \\
        \hspace*{1em}w/o Residual & 0.8B & 66.6 & 54.9 & 50.5 & 32.9 & 47.3 & 35.1 & 55.5 & 45.4 & 48.5 \\
        \hspace*{1em}w/o Whitening & 0.8B & 65.4 & 54.2 & 48.8 & 32.9 & 45.7 & 32.8 & 53.4 & 44.9 & 47.2 \\
        \hspace*{1em}w/o both & 0.8B & 65.2 & 54.1 & 48.0 & 32.5 & 45.7 & 32.9 & 53.6 & 44.8 & 47.1 \\
        \midrule
        \remcoGrayLabel{0.145\textwidth}{\textbf{\newmethod{}}} & 2B & 71.4 & 59.2 & 52.9 & 40.0 & 53.2 & 42.5 & 58.1 & 47.4 & 53.1 \\
        \hspace*{1em}w/o Residual & 2B & 70.8 & 58.8 & 52.3 & 39.4 & 52.8 & 42.0 & 57.6 & 47.0 & 52.6 \\
        \hspace*{1em}w/o Whitening & 2B & 69.5 & 57.6 & 51.2 & 39.7 & 51.2 & 39.9 & 55.7 & 46.4 & 51.4 \\
        \hspace*{1em}w/o both & 2B & 69.7 & 57.8 & 51.3 & 39.8 & 51.4 & 40.0 & 55.7 & 46.5 & 51.5 \\
        \midrule
        \remcoGrayLabel{0.145\textwidth}{\textbf{\newmethod{}}} & 4B & 73.9 & 63.7 & 56.1 & 44.8 & 53.2 & 44.3 & 61.1 & 47.7 & 55.6 \\
        \hspace*{1em}w/o Residual & 4B & 73.4 & 63.2 & 55.5 & 44.2 & 52.7 & 43.9 & 60.7 & 47.4 & 55.1 \\
        \hspace*{1em}w/o Whitening & 4B & 72.4 & 61.8 & 53.5 & 43.3 & 50.8 & 41.7 & 57.9 & 46.6 & 53.5 \\
        \hspace*{1em}w/o both & 4B & 72.4 & 61.9 & 53.7 & 43.4 & 51.1 & 41.9 & 58.0 & 46.8 & 53.7 \\
        \bottomrule
    \end{tabular*}
\end{table*}

To assess the contribution of sampling and learnable tokens,
Table~\ref{tab:additive_components} progressively adds multi-resolution encoding, 224 learnable target tokens, 8 learnable query tokens, and inference-time dehomogenization to ColQwen3.5-0.8B.
Multi-resolution encoding uses the shared seven-view sampling scheme.
Before introducing learnable target or query tokens, the corresponding representation retains native visual-patch or original text-position embeddings, respectively. Raw visual vectors are retained without clustering.
Tokens denotes the maximum visual-token count for raw encodings and the fixed number of target tokens for learned encodings.
We observe: 1) \textbf{Multi-resolution encoding improves uncompressed retrieval.}
Retaining raw 7-view vectors gains 4.0 points on the V1+V2 average and 6.1 points on V3 over the 1-view baseline, supporting the value of regional detail alongside global context.
2)~\textbf{Learnable query tokens improve compact matching.}\nopagebreak[4]
Compressing these vectors into 224 learnable target tokens lowers the V1+V2 average by 4.9 points and V3 by 9.0 points, suggesting incomplete preservation of matching cues.
At the same document token budget, adding 8 learnable query tokens improves the V1/V2 average by 1.8 points and V3 by 4.9 points, with a 5.1-point gain on V2.
This learned query--target configuration also outperforms native ColQwen3.5, raising the V1+V2 average from 77.9 to 78.8 and V3 from 45.1 to 47.1 with 224 target vectors rather than up to 1024 visual vectors.
These gains suggest that jointly trained learnable query and target tokens enable more effective compact matching than native token representations.
With the final dehomogenization step, the complete 224-token model reaches 79.8 on V1+V2 and 49.0 on V3. Its component effects are examined in the dedicated inference-time ablation below.
Compact matching retains part of the raw 7-view retrieval gain while requiring substantially fewer target vectors.

\begin{figure*}[!t]
    \color{black}
    \centering
    \subfloat[4 query tokens\label{fig:joint_token_budget_query4}]{\includegraphics[width=0.32\textwidth]{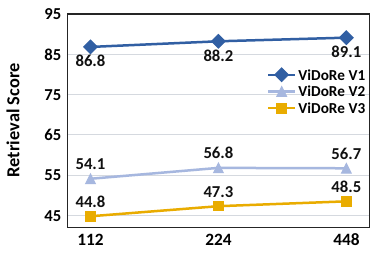}}
    \hfil
    \subfloat[8 query tokens\label{fig:joint_token_budget_query8}]{\includegraphics[width=0.32\textwidth]{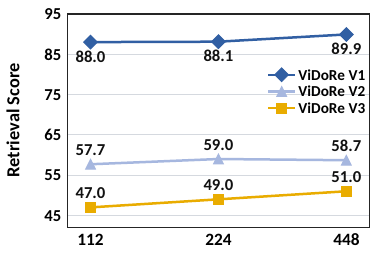}}
    \hfil
    \subfloat[16 query tokens\label{fig:joint_token_budget_query16}]{\includegraphics[width=0.32\textwidth]{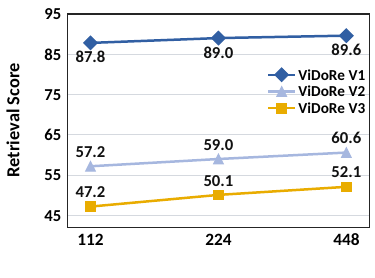}}
    \caption{Ablation of query and target token budgets. ViDoRe V1/V2 use NDCG@5, and ViDoRe V3 uses NDCG@10. Each panel varies the target-token budget at a fixed query-token budget.}
    \label{fig:joint_token_budget}
\end{figure*}

\begin{figure*}[!t]
    \color{black}
    \centering
    \subfloat[ViDoRe V1\label{fig:granularity_set_v1}]{\includegraphics[width=0.32\textwidth]{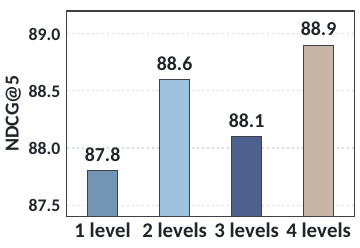}}
    \hfil
    \subfloat[ViDoRe V2\label{fig:granularity_set_v2}]{\includegraphics[width=0.32\textwidth]{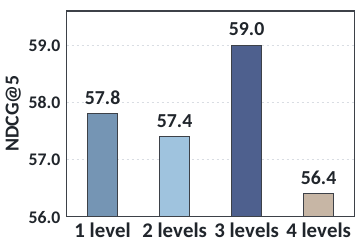}}
    \hfil
    \subfloat[ViDoRe V3\label{fig:granularity_set_v3}]{\includegraphics[width=0.32\textwidth]{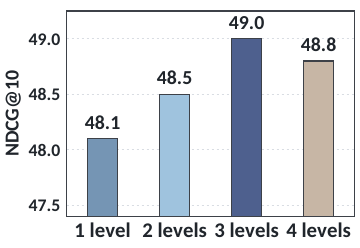}}
    \caption{Ablation of multi-resolution sampling and encoding under a fixed representation budget. ViDoRe V1/V2 use NDCG@5, and ViDoRe V3 uses NDCG@10. Levels cumulatively add grids in the order $1\times1$, $1\times2$, $2\times2$, $2\times3$.}
    \label{fig:granularity_set}
\end{figure*}

\subsubsection{Ablation on Compression Strategies}
To assess the effectiveness--efficiency trade-off of learned compression,
Table~\ref{tab:compression_strategies} compares four strategies using the 0.8B backbone and 224 visual tokens per page, reporting mean encoding latency on the full ViDoRe V3 Computer Science corpus.
The three post-hoc baselines compress raw vectors from the same frozen seven-view RMRL encoder.
HAC~\cite{murtagh2012algorithms} merges token groups using Ward's minimum-variance criterion. K-Means~\cite{lloyd1982least} alternates Euclidean nearest-centroid assignments and cluster-mean updates. 1D Pooling averages contiguous token intervals.
Ours uses the complete \newmethod{} configuration.
We observe: 1) \textbf{End-to-end supervision improves compact retrieval.} \newmethod{} improves Avg. by 0.7 points over HAC and 0.4 points over K-Means. On OOD V2, these gains increase to 4.0 and 2.5 points, respectively. These results support applying retrieval supervision directly to compact query and target representations to retain transferable matching cues. 2) \textbf{Learned compression reduces encoding latency.} HAC corresponds to \method{}~\cite{zhu2026mure} implemented with the Qwen3.5 backbone. \newmethod{} reduces end-to-end document-encoding latency from 2078.3 to 932.4 ms/page, 55.1\% lower than HAC and 8.4\% lower than K-Means. Learnable target tokens produce compact outputs within the encoder forward pass, avoiding a clustering stage. At this budget, the system combines a higher V1/V2 average with faster document encoding than HAC.

\endgroup

\subsubsection{Ablation on Query and Target Token Budgets}
To study joint capacity allocation, Fig.~\ref{fig:joint_token_budget} compares 9 separately trained 0.8B configurations using 4, 8, or 16 query tokens and 112, 224, or 448 target tokens. The sampling grids, {target-token allocation ratio} of $1:2:4$, and inference processing are fixed. We observe: 1) \textbf{{Target-token expansion} improves retrieval across benchmarks.} Expanding from 112 to 448 {target tokens} improves V1, V2, and V3 at every tested {query-token budget}. With 8 {query tokens}, V1 gains 1.9 points, V2 gains 1.0 points, and V3 gains 4.0 points. V2 nevertheless decreases by 0.3 points from 224 to 448 target tokens. Each MaxSim term considers more {target tokens}. 2) \textbf{{Query-token expansion} yields conditional gains.} Increasing {query tokens} from 8 to 16 with 112 {target tokens} lowers V1 by 0.2 points and V2 by 0.5 points but raises V3 by 0.2 points. With 448 {target tokens}, it raises V2 by 1.9 points and V3 by 1.1 points but lowers V1 by 0.3 points. {Query-token expansion} adds MaxSim terms at a fixed {target-token budget}. These mixed effects support joint {query--target token-budget} selection.

\subsubsection{Ablation on Multi-Resolution Sampling and Encoding}
To study granularity under a fixed representation budget, Fig.~\ref{fig:granularity_set} compares 4 separately trained 0.8B models, progressively adding the 1$\times$1, 1$\times$2, 2$\times$2, and 2$\times$3 grids. All models use 8 query tokens and 224 target tokens with identical inference processing, redistributing target tokens across included levels. Additional crops increase the visual input while the representation budget remains fixed. We report NDCG@5 for V1/V2 and NDCG@10 for V3. We observe: 1) \textbf{Multi-resolution evidence improves compact retrieval.} Relative to 1-level encoding, the 3-level configuration improves V1 by 0.3 points, V2 by 1.2 points, and V3 by 0.9 points. 2) \textbf{3 levels favor out-of-domain generalization.} Three levels give the highest scores on V2 and V3, and four levels give the highest V1 score. We use three levels by default at this representation budget.

\subsubsection{Ablation on Inference-Time Token Dehomogenization}
To isolate the individual and joint effects of dehomogenization,
Tables~\ref{tab:spectral_group_v1v2} and~\ref{tab:spectral_group_v3} evaluate {Query Whitening}, {Target-Group Residual Updates}, and their combination at 0.8B, 2B, and 4B. At each scale, variants share one trained encoder with 8 query tokens and 224 target tokens, varying only inference-time processing. We observe: 1) \textbf{Whitening provides the larger retrieval gain.} With {Residual} retained, removing {Whitening} lowers the V1+V2 average and V3 at all {3} backbone scales. At 4B, the decreases are 1.6 and 2.1 points, respectively. Spectral reweighting attenuates dominant shared query directions before MaxSim matching. 2)~\textbf{{Residual complements \mbox{Whitening}}.} With {Whitening} retained, adding {Residual} improves the V1+V2 average and V3 across all {3} scales. At 4B, it adds 0.8 points on the V1+V2 average, 0.5 points on V3, and 3.7 points on ESG Reports. {Residual attenuates} shared directions across {target-token groups} and complements within-query {Whitening}, improving retrieval without \mbox{increasing {token counts}}.

\endgroup

\flushbottom
\begingroup
\color{black}
\section{Conclusion and Future Work}

{In this paper, we present \newmethod{}, an end-to-end visual document retrieval framework {under the \paradigm{} paradigm that combines multi-resolution encoding} with learnable token compression.
{Multi-resolution sampling and shared VLM encoding capture complementary global structure and local details, while resolution-level Matryoshka representation learning (RMRL) jointly optimizes coarse-to-fine nested representations for flexible retrieval budgets without retraining.}
Learnable target tokens strengthen this hierarchy with compact, input-dependent target tokens trained directly under the RMRL retrieval objective, replacing post-hoc clustering, while learnable query tokens extend supervised compression to queries.
Training-free inference-time token dehomogenization further reduces redundant matching directions within queries and across target-token groups at fixed token budgets.
Experiments on ViDoRe V1, V2, and V3 show that \newmethod{} outperforms strong baselines. On V3 Computer Science, a compact variant improves retrieval over same-backbone ColQwen3.5 with lower vector storage and online retrieval latency. The analyses show that whole-page and regional evidence complement each other under a fixed output budget and that a single model supports several retrieval budgets through nested prefixes.}

\begin{samepage}
{{Looking ahead, we aim to further advance \paradigm{} through adaptive multi-resolution sampling} and representation allocation {guided by document layout complexity.
We will also explore its extension to long-form video retrieval and visual RAG to integrate global context and localized evidence across broader modalities and tasks.}}

\end{samepage}
\endgroup

\IEEEtriggeratref{45}

\end{document}